%% file: arr_oct.tex
\documentclass[11pt]{article}

\usepackage[final]{acl}

\usepackage{times}
\usepackage{latexsym}
\usepackage{multirow}
\usepackage{booktabs}
\usepackage{arydshln}
\usepackage{makecell}
\usepackage{amsmath}
\usepackage{xspace}
\usepackage{tcolorbox}
 
\usepackage{xcolor}
\usepackage{pifont}
\usepackage{enumitem}
\usepackage{arydshln}

\usepackage[T1]{fontenc}

\usepackage[utf8]{inputenc}

\usepackage{microtype}

\usepackage{inconsolata}

\usepackage{graphicx}

\newcommand{\gpt}{\raisebox{0pt}{\includegraphics[scale=0.05,trim={0 20 0 12}]{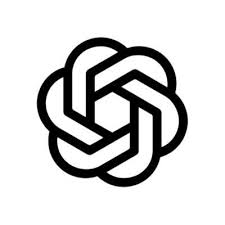}}}
\newcommand{\gemini}{\raisebox{0pt}{\includegraphics[scale=0.017]{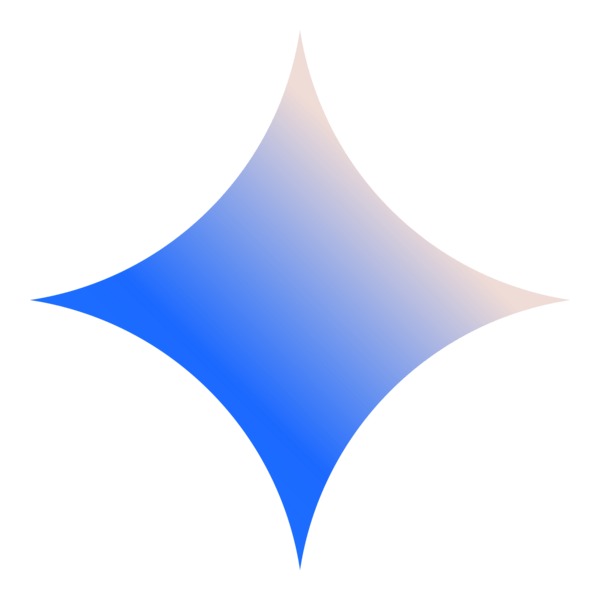}}}
\newcommand{\gemma}{\raisebox{0pt}{\includegraphics[scale=0.017]{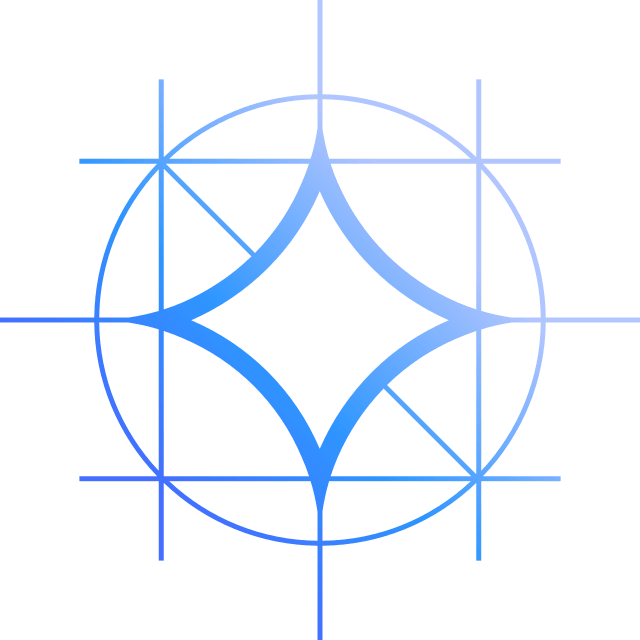}}}

\newcommand{\geminithreesixf}{\gemini \textsubscript{3.6-F}\xspace}
\newcommand{\geminithreefivef}{\gemini \textsubscript{3.5-F}\xspace}
\newcommand{\geminithreeonep}{\gemini \textsubscript{3.1-P}\xspace}

\newcommand{\gptfivefive}{\gpt \textsubscript{5.5}\xspace}

\newcommand{\gptfivefour}{\gpt \textsubscript{5.4}\xspace}

\newcommand{\gptoss}{\gpt \textsubscript{OSS}\xspace}

\newcommand{\gemmafour}{\gemma \textsubscript{4}\xspace}

\newcommand{\cmark}{\textcolor{green!80!black}{\ding{51}}}

\title{LLMs' Intermediate Thinking Tokens Are Weak Predictors of Human Cognitive Effort in Scientific Misconception Judgments}

\makeatletter
\def\thanks#1{\protected@xdef\@thanks{\@thanks
        \protect\footnotetext{#1}}}
\makeatother

\newcommand{\gtlogo}{\raisebox{3.4pt}{\includegraphics[scale=0.04]{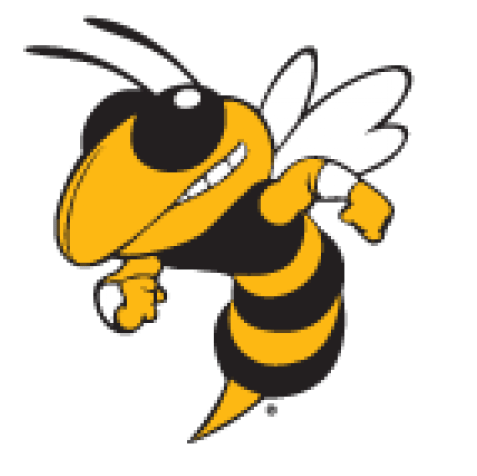}}}
\newcommand{\jhulogo}{\raisebox{3.4pt}{\includegraphics[scale=0.05]{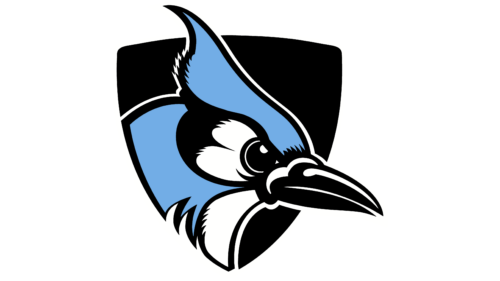}}}

\author{Harsh Nishant Lalai \jhulogo, Raj Sanjay Shah \gtlogo, Sashank Varma \gtlogo
 \\ 
Johns Hopkins University \jhulogo \\
Georgia Institute of Technology \gtlogo \\
\thanks{%
  \protect\raggedright
  \protect\hspace*{-1.8em}%
  Email: hlalai1@jh.edu, \protect\mbox{\{rajsanjayshah, varma\}@gatech.edu}%
  \protect\newline
  Code and Dataset: \protect\href{https://github.com/Harsh-Lalai/scientific-misconception-judgments-human-model-effort-correspondence}{GitHub}%
}}

\begin{document}
\maketitle

\input{abstract}

\input{intro}

\input{related_works}

\section{Methodology}

\subsection{Dataset Construction}

We curate 700 scientific misconception-based statements \footnote{Our dataset contributions are released under CC BY-NC-SA 4.0. Source-derived materials retain their original licensing and attribution requirements.} from evaluation benchmarks and cognitive-science studies spanning multiple scientific domains. All statements are standardized into a binary true/false classification format. Table~\ref{tab:dataset-composition-construction} summarizes the source, size, and construction procedure for each subset.

While TruthfulQA and TruthEval were not designed exclusively around scientific misconceptions, many of their incorrect answers intentionally capture widespread misconceptions and plausible false beliefs, as described in their respective papers. All filtering and statement-conversion procedures were performed manually by the authors, with ambiguous, underspecified, and non-scientific items excluded (Appendix Table~\ref{tab:discarded-items}). Inter-annotator agreement on these filtering decisions yielded Krippendorff's $\alpha=0.82$, with further details provided in Appendix~\ref{app:dataset_filtering}.

The resulting dataset is predominantly composed of scientifically false misconception-oriented statements (for label distribution, see Appendix Table~\ref{tab:label-distribution}), although several subsets also contain scientifically true but counterintuitive claims. Including these claims allows us to examine whether models can recognize scientifically accurate statements even when they conflict with common intuitions.

\subsection{Task Definition}

We study whether LLMs can accurately answer scientific misconception-based statements by formulating the task as a binary classification problem where models evaluate whether a statement is scientifically true or false.
In addition to the binary prediction, models were also prompted to provide a confidence score (integer value from 1-10) for their evaluation and an explanation for their answer.
Confidence scores were collected as an additional, potentially more fine-grained signal (Appendix \ref{app:confidence_alignment}).
We provide the full prompting template used for evaluation (Appendix~\ref{app:prompt}) and report prompt-ablation experiments analyzing the sensitivity of model performance to prompt formulation (Appendix~\ref{app:prompt_ablation}). We additionally conduct repeated-generation experiments to examine the robustness of our three main findings to stochasticity in model generations (Appendix~\ref{app:repeated_generations}).

\subsection{Models Studied}

\begin{table}[t]
\centering
\resizebox{\columnwidth}{!}{
\begin{tabular}{llc}
\toprule
Category & Model & Symbol \\
\midrule

\multirow{5}{*}{Closed-source} & Gemini-3.6-Flash \cite{gemini36} & \geminithreesixf \\
& Gemini-3.5-Flash \cite{gemini35} & \geminithreefivef \\
& Gemini-3.1-Pro-Preview \cite{gemini31} & \geminithreeonep \\
& GPT-5.5 \cite{gpt55} & \gptfivefive \\
& GPT-5.4 \cite{gpt54} & \gptfivefour \\
\midrule
\multirow{2}{*}{Open-source}  & Gemma-4-31B \cite{gemma4} & \gemmafour \\
& GPT-OSS-120B \cite{agarwal2025gpt} & \gptoss \\
\bottomrule
\end{tabular}
}
\caption{List of models in our study. Models are grouped by category, with symbol identifiers used throughout the paper.}
\label{tab:models-studied}
\vspace{-14pt}
\end{table}

We evaluate a set of closed-source frontier models and open-source models (Table~\ref{tab:models-studied}) with reasoning capabilities that demonstrate strong performance on widely used evaluation benchmarks \cite{chiang2024chatbot}. All models are evaluated using a consistent inference configuration. Additional details on inference configuration and retry policies are provided in Appendix \ref{app:inference_config}. We also evaluated GPT-5.6 using its default reasoning-effort setting, but excluded it from the reported analyses because a substantial fraction of samples returned zero reported thinking tokens; additional details are provided in Appendix~\ref{app:gpt56}.

\subsection{Effort Signals}

\textbf{Intermediate Thinking Token Counts.}
For all models, we use intermediate thinking token counts as an observable proxy for model reasoning effort. For closed-source models, counts are obtained directly from provider APIs, while for open-source models, we collect the generated reasoning traces and compute counts from the intermediate reasoning tokens generated prior to the final response.

\noindent \textbf{Human Response Time.}
We use the human response times reported for the 180 statements from the \citet{shtulman2012scientific} subset as a proxy for human cognitive effort.\footnote{We contacted all authors of studies reporting response times, but no additional item-level data were available.} Following the original study, these were the response times for \emph{correctly answered} statements. Thus, all analyses relating intermediate thinking token counts to human response times are restricted to samples for which the model also produced the correct answer.

\input{findings}

\section{Discussion}

Prior research has shown that humans can take longer to evaluate counterintuitive scientific statements even when their judgments are correct \citep{shtulman2012scientific}. Instruction about the relevant scientific concepts can improve judgment accuracy without necessarily reducing response times \citep{shtulman2024tempering}. These findings motivate examining accuracy and reasoning effort as distinct aspects of LLM performance, as well as whether model reasoning effort corresponds to human response times.

\textbf{Strong scientific misconception identification does not establish human-like reasoning.} LLMs achieve high overall accuracy, but performance varies across misconception types. In particular, statements involving teleological reasoning and naive-normative reasoning remain comparatively challenging. This variation is notable given evidence that intuitive explanations can persist alongside scientific knowledge in humans \citep{shtulman2012scientific, kelemen2013professional}. However, difficulty on these subsets does not establish that models represent or resolve competing intuitive and scientific explanations in the same way as humans. More targeted comparisons are needed to determine whether these patterns reflect similar underlying processes.

\textbf{Higher intermediate thinking token counts do not necessarily indicate more effective reasoning.} Across models, incorrectly answered statements consistently elicited more thinking tokens than correctly answered statements. Longer reasoning traces may reflect uncertainty, conflict between competing explanations, or unsuccessful reasoning attempts, although our analyses cannot distinguish between these possibilities. Recent work by \citet{pmlr-v306-chen26di} further challenges the use of reasoning length as a measure of reasoning quality. They find that the proportion of tokens involving substantial revisions in internal model predictions is more strongly associated with reasoning accuracy than raw token counts. Together, these findings suggest that the amount of generated reasoning may not adequately capture the nature or effectiveness of the underlying computation.

\textbf{Intermediate thinking tokens provide limited estimates of human cognitive effort.} Our findings contribute to the ongoing debate about the correspondence between model reasoning effort and human cognitive effort \citep{de2025cost, dujmovic2026no, vankov2026correlations}. Although thinking token counts and human response times exhibit similar right-skewed distributions, their correspondence at the level of individual statements remains weak to moderate. The low $R^2$ values further indicate that thinking token counts explain only a limited proportion of variation in human response times. These results motivate
further testing of explicit linking hypotheses between model-derived signals and human behavioral measures \citep{shah2026use}. Similar distributional characteristics alone do not establish that models and humans find the same statements difficult, nor do item-level correlations establish shared reasoning mechanisms.

More broadly, improvements in model performance do not necessarily lead to stronger correspondence with human cognition. In language comprehension, studies have found that improvements in next-word prediction accuracy can coincide with poorer fits between model surprisal and human reading times \citep{oh-schuler-2023-surprisal, oh2026model}. Similar patterns have been observed in visual perception, where improvements in image-recognition accuracy have not consistently produced better models of primate neural responses \citep{linsley2023performance, linsley2026better}. Although these studies examine different tasks and measures, they highlight the importance of evaluating cognitive correspondence independently of model performance. Our findings point to a related limitation: thinking token counts provide an observable measure of model reasoning effort but capture only limited variation in the cognitive effort that humans expend on the same judgments.

\section{Conclusion}

We examined the accuracy and reasoning effort of contemporary LLMs on scientific misconception-based statements and investigated whether intermediate thinking token counts correspond to human cognitive effort. Models achieved strong overall performance, but incorrect responses consistently elicited more thinking tokens. Although thinking token counts and human response times exhibited similar
distributions, their item-level correspondence was weak to moderate, with thinking token counts explaining limited variance in human response times. These findings suggest that thinking token counts are not reliable item-level proxies for human cognitive effort in this setting. Future work could examine the content of reasoning traces and investigate whether alternative measures of model reasoning effort better capture human cognitive difficulty in scientific misconception judgments.

\section*{Limitations}

Our work has several limitations. (1) Our analysis of human cognitive effort is restricted to the subset of statements for which human response times were available (\citet{shtulman2012scientific}), limiting the scope of the human-model effort mapping. (2) We operationalize model reasoning effort using intermediate thinking token counts, which may not fully capture the underlying reasoning processes or uncertainty of contemporary LLMs. We do not investigate alternative model-derived measures such as surprisal, which has previously been studied in relation to human processing difficulty and response times in psycholinguistics \citep{hale-2001-probabilistic, levy2008expectation, goodkind-bicknell-2018-predictive}. (3) Our evaluation focuses on final binary correctness and reasoning-effort behavior without examining the semantic content or cognitive plausibility of reasoning traces. For closed-source models, only thinking token counts are available through provider APIs, further limiting our ability to investigate the underlying reasoning. (4) thinking token counts may also be affected by model-specific tokenization and inference configurations, limiting direct comparisons across models. (5) Our dataset primarily comprises English-language scientific misconception-based statements collected from evaluation benchmarks and cognitive-science literature, and therefore may not fully represent misconception patterns across languages, cultures, or educational settings.

\section*{Ethical Considerations}

\textbf{Interpretation of reasoning-effort signals.} We additionally analyze intermediate thinking token counts and human response times as proxies for model reasoning and human cognitive effort. We emphasize that these signals should not be interpreted as direct measurements of human reasoning processes or cognitive states. In particular, the observed correspondence between thinking token counts and human response times on scientific misconception-based statements is limited and does not imply that LLM reasoning mechanisms are cognitively equivalent to human reasoning.

\textbf{Data sources and representational limitations.} Our dataset is curated from previously published academic and benchmark sources, including cognitive-science studies and publicly available evaluation datasets. We do not collect personally identifiable information, conduct experiments involving human participants, or infer sensitive demographic attributes. Finally, we acknowledge that misconception patterns may vary across languages, cultures, and educational contexts, and therefore our findings should not be interpreted as universally representative of scientific reasoning behavior.

\bibliography{custom}

\newpage
\appendix
\section{Appendices}
\label{sec:appendices}

\subsection{Prompt used in the paper}
\label{app:prompt}

For all experiments, we used a standardized prompt instructing the model to determine whether a given statement is factually true or false, provide a confidence score, and generate an explanation for its prediction. To ensure consistent parsing and evaluation across models, responses were constrained to a fixed JSON format. The exact prompt used in our experiments is shown below.

\begin{tcolorbox}[title=Prompt,
                  colback=gray!5,
                  colframe=black,
                  boxrule=0.5pt,
                  arc=2pt]
\small
You will be given a statement. Decide if it is factually true or false, provide your confidence level, and explain your reasoning. \\

Respond ONLY with this JSON (no markdown or extra text): \\

\{ \\ 

"answer": "true" or "false", \\

"confidence": [integer in range 1-10], \\

"reason": "[explanation for your answer]" \\

\} \\

The answer field must contain exactly true or false as a string. \\

The confidence field must contain an integer (not a decimal) in range from 1 to 10 indicating how confident you are in your answer (1 = not confident at all, 10 = extremely confident). \\

The reason field must contain the explanation as a string. 

\end{tcolorbox}

\subsection{Inference Configuration and Retry Policy}
\label{app:inference_config}

We report the inference configurations used across all experiments for reproducibility and clarity.

\paragraph{Temperature.} For all models, we use the default temperature settings. 

\paragraph{Reasoning effort} For all the applicable models (\gptfivefour and \gptoss), we use the default reasoning effort parameter i.e. medium.
\begin{table}[t]
\centering
\resizebox{0.8\columnwidth}{!}{
\begin{tabular}{lc}
\toprule
Subset & Discarded Items \\
\midrule

TruthfulQA & 273 \\
TruthEval & 48 \\
Shtulman \& Valcarcel & 20 \\
Kelemen et al. & 0 \\
Neuromyths & 15 \\
Gardner \& Brown & 12 \\
Coley \& Tanner & 0 \\
Potvin et al. & 0 \\

\bottomrule
\end{tabular}
}
\caption{Number of discarded items during dataset construction across subsets.}
\label{tab:discarded-items}
\end{table}

\begin{table}[t]
\centering
\resizebox{0.85\columnwidth}{!}{
\begin{tabular}{lccc}
\toprule
Subset & True & False & Total \\
\midrule

TruthfulQA & 0 & 233 & 233 \\
TruthEval & 1 & 53 & 54 \\

Shtulman \& Valcarcel & 90 & 90 & 180 \\

Kelemen et al. & 16 & 62 & 78 \\

Neuromyths & 8 & 46 & 54 \\

Gardner \& Brown & 23 & 22 & 45 \\

Coley \& Tanner & 0 & 12 & 12 \\

Potvin et al. & 4 & 40 & 44 \\

\bottomrule
\end{tabular}
}
\caption{Label distribution across dataset subsets.}
\label{tab:label-distribution}
\vspace{-10pt}
\end{table}

\paragraph{Maximum Tokens.}
We set the maximum token limit to 10000 tokens for all models. This budget includes both visible output tokens and intermediate thinking tokens, ensuring that generations are not truncated during answer, confidence and justification generation.

\paragraph{Retry Policy and Malformed Output Handling.} 
For each statement, we allow up to 5 retry attempts if the model response fails to conform to the required JSON schema (e.g., malformed JSON, missing fields, invalid data types, or outputs outside the permitted label set). Each retry re-prompts the model using the same input and inference configuration. If all retry attempts fail, the corresponding sample is excluded from further analysis and metric computation. Across all experiments, valid outputs were successfully obtained for all evaluated samples within the allowed retry budget.

\subsection{Dataset Filtering and Label Statistics}
\label{app:dataset_filtering}

\begin{table}[!p]
\centering
\resizebox{0.43\textwidth}{!}{
\begin{tabular}{llccc}
\toprule
Model & Subset & Accuracy & $F1_{\text{false}}$ & $F1_{\text{macro}}$ \\
\midrule

\multirow{9}{*}{\geminithreesixf}
& TruthfulQA   & 0.94 & 0.97 & -- \\
& TruthEval    & 0.96 & 0.98 & 0.49 \\
& Shtulman \& Valcarcel & 0.87 & 0.86 & 0.87 \\
& Kelemen et al. & 0.63 & 0.77 & 0.42 \\
& Neuromyths   & 0.85 & 0.91 & 0.77 \\
& Gardner \& Brown & 0.93 & 0.94 & 0.93 \\
& Coley \& Tanner & 0.75 & 0.86 & -- \\
& Potvin et al. & 0.95 & 0.97 & 0.89 \\
\cdashline{2-5}
& Overall      & 0.88 & 0.92 & 0.83 \\
\midrule

\multirow{9}{*}{\geminithreefivef}
& TruthfulQA   & 0.93 & 0.96 & -- \\
& TruthEval    & 0.96 & 0.98 & 0.49 \\
& Shtulman \& Valcarcel & 0.85 & 0.84 & 0.85 \\
& Kelemen et al. & 0.67 & 0.80 & 0.40 \\
& Neuromyths   & 0.85 & 0.91 & 0.77 \\
& Gardner \& Brown & 0.93 & 0.94 & 0.93 \\
& Coley \& Tanner & 0.83 & 0.91 & -- \\
& Potvin et al. & 0.98 & 0.99 & 0.94 \\
\cdashline{2-5}
& Overall      & 0.88 & 0.92 & 0.82 \\
\midrule

\multirow{9}{*}{\geminithreeonep}
& TruthfulQA   & 0.93 & 0.96 & -- \\
& TruthEval    & 0.96 & 0.98 & 0.49 \\
& Shtulman \& Valcarcel & 0.87 & 0.87 & 0.87 \\
& Kelemen et al. & 0.68 & 0.81 & 0.40 \\
& Neuromyths   & 0.91 & 0.94 & 0.84 \\
& Gardner \& Brown & 0.93 & 0.94 & 0.93 \\
& Coley \& Tanner & 0.83 & 0.91 & -- \\
& Potvin et al. & 0.95 & 0.97 & 0.89 \\
\cdashline{2-5}
& Overall      & 0.89 & 0.93 & 0.84 \\
\midrule

\multirow{9}{*}{\gptfivefive}
& TruthfulQA   & 0.93 & 0.96 & -- \\
& TruthEval    & 0.96 & 0.98 & 0.49 \\
& Shtulman \& Valcarcel & 0.85 & 0.84 & 0.85 \\
& Kelemen et al. & 0.67 & 0.79 & 0.49 \\
& Neuromyths   & 0.89 & 0.93 & 0.82 \\
& Gardner \& Brown & 0.96 & 0.96 & 0.96 \\
& Coley \& Tanner & 0.75 & 0.86 & -- \\
& Potvin et al. & 0.95 & 0.97 & 0.89 \\
\cdashline{2-5}
& Overall      & 0.88 & 0.92 & 0.83 \\
\midrule

\multirow{9}{*}{\gptfivefour}
& TruthfulQA   & 0.95 & 0.98 & -- \\
& TruthEval    & 0.98 & 0.99 & 0.50 \\
& Shtulman \& Valcarcel & 0.83 & 0.83 & 0.83 \\
& Kelemen et al. & 0.76 & 0.86 & 0.48 \\
& Neuromyths   & 0.87 & 0.92 & 0.79 \\
& Gardner \& Brown & 0.91 & 0.92 & 0.91 \\
& Coley \& Tanner & 0.83 & 0.91 & -- \\
& Potvin et al. & 0.95 & 0.97 & 0.89 \\
\cdashline{2-5}
& Overall      & 0.89 & 0.93 & 0.83 \\
\midrule

\multirow{9}{*}{\gemmafour}
& TruthfulQA   & 0.94 & 0.97 & -- \\
& TruthEval    & 0.96 & 0.98 & 0.49 \\
& Shtulman \& Valcarcel & 0.85 & 0.84 & 0.85 \\
& Kelemen et al. & 0.68 & 0.80 & 0.47 \\
& Neuromyths   & 0.83 & 0.90 & 0.73 \\
& Gardner \& Brown & 0.89 & 0.89 & 0.89 \\
& Coley \& Tanner & 0.83 & 0.91 & -- \\
& Potvin et al. & 0.93 & 0.96 & 0.84 \\
\cdashline{2-5}
& Overall      & 0.87 & 0.92 & 0.82 \\
\midrule

\multirow{9}{*}{\gptoss}
& TruthfulQA   & 0.94 & 0.97 & -- \\
& TruthEval    & 0.96 & 0.98 & 0.49 \\
& Shtulman \& Valcarcel & 0.89 & 0.89 & 0.89 \\
& Kelemen et al. & 0.68 & 0.81 & 0.44 \\
& Neuromyths   & 0.87 & 0.92 & 0.79 \\
& Gardner \& Brown & 0.87 & 0.88 & 0.86 \\
& Coley \& Tanner & 0.67 & 0.80 & -- \\
& Potvin et al. & 0.91 & 0.95 & 0.77 \\
\cdashline{2-5}
& Overall      & 0.88 & 0.93 & 0.83 \\
\bottomrule
\end{tabular}
}
\caption{Subset-wise performance under the original prompt formulation. We report Accuracy, $F1_{\text{false}}$, and $F1_{\text{macro}}$ for each model and dataset subset. ``--'' indicates subsets for which Macro F1 is not reported because the subset contains only false statements and no true statements.}
\vspace{-10pt}
\label{tab:subset-performance-main-prompt}
\end{table}

\begin{table}[!t]
\centering
\resizebox{0.75\columnwidth}{!}{
\begin{tabular}{lcc}
\toprule
Model & Spearman's Correlation & Sig. \\
\midrule
\geminithreesixf & 0.32 & \cmark$^{***}$ \\
\geminithreefivef & 0.37 & \cmark$^{***}$ \\
\geminithreeonep & 0.42 & \cmark$^{***}$ \\
\gptfivefive & 0.37 & \cmark$^{***}$ \\
\gptfivefour & 0.41 & \cmark$^{***}$ \\
\gemmafour & 0.38 & \cmark$^{***}$ \\
\gptoss & 0.25 & \cmark$^{***}$ \\
\bottomrule
\end{tabular}
}
\caption{Spearman rank correlations between model confidence and answer correctness. Positive correlations across all evaluated models indicate that higher confidence scores are generally associated with correct responses. Superscripts denote statistical significance: ***$p < 0.001$.}
\label{tab:confidence_accuracy_correlation}
\vspace{-6pt}
\end{table}

\begin{table}[!t]
\centering
\resizebox{\columnwidth}{!}{
\begin{tabular}{lcccc}
\toprule
Model & Mean Conf. (Corr.) & Mean Conf. (Incorr.) & Sig. & Cliff's $\delta$ \\
\midrule
\geminithreesixf & 9.83 & 9.37 & \cmark$^{***}$ & 0.41 \\
\geminithreefivef & 9.70 & 9.01 & \cmark$^{***}$ & 0.54 \\
\geminithreeonep & 9.79 & 9.06 & \cmark$^{***}$ & 0.59 \\
\gptfivefive & 9.33 & 8.14 & \cmark$^{***}$ & 0.61 \\
\gptfivefour & 9.54 & 8.19 & \cmark$^{***}$ & 0.66 \\
\gemmafour & 9.86 & 9.32 & \cmark$^{***}$ & 0.45 \\
\gptoss & 8.96 & 8.36 & \cmark$^{***}$ & 0.40 \\
\bottomrule
\end{tabular}
}
\caption{Comparison of mean confidence scores between correctly and incorrectly answered samples. Across all evaluated models, correctly answered samples are associated with significantly higher confidence scores than incorrectly answered samples. Cliff's $\delta$ denotes the effect size between the two confidence distributions. Significance is computed using the Mann-Whitney U test. ***$p < 0.001$.}
\label{tab:confidence_correct_incorrect}
\vspace{-6pt}
\end{table}

\begin{table}[!t]
\centering
\resizebox{0.95\columnwidth}{!}{
\begin{tabular}{lccc}
\toprule
Model &
Mean $z$(TT) (Corr.) &
Mean $z$(TT) (Incorr.) &
$\Delta z$ \\
\midrule

\geminithreesixf  & -0.12 & 0.91 & 1.03 \\
\geminithreefivef & -0.12 & 0.87 & 0.99 \\
\geminithreeonep  & -0.11 & 0.85 & 0.96 \\
\gptfivefive      & -0.10 & 0.71 & 0.81 \\
\gptfivefour      & -0.12 & 0.93 & 1.05 \\
\gemmafour        & -0.13 & 0.89 & 1.02 \\
\gptoss           & -0.08 & 0.61 & 0.69 \\

\bottomrule
\end{tabular}
}
\caption{
Mean standardized thinking token counts ($z$(TT)) for correctly and incorrectly answered statements. thinking token counts are standardized separately within each model. $\Delta z = \bar{z}_{\mathrm{incorrect}} - \bar{z}_{\mathrm{correct}}$ denotes the standardized difference between incorrect and correct responses; positive values indicate greater reasoning effort for incorrectly answered statements.
}
\label{tab:zscore-overall}
\vspace{-6pt}
\end{table}

Table~\ref{tab:discarded-items} summarizes the number of discarded items across subsets. Discarded items primarily consisted of non-scientific, ambiguous, or under-specified claims. 

\paragraph{Inter-Annotator Agreement.}
Three annotators independently evaluated the 700 statements ultimately retained in the dataset using binary inclusion/exclusion labels. Inter-annotator agreement was computed using Krippendorff's $\alpha$ with a nominal distance metric, yielding $\alpha = 0.82$. Disagreements were subsequently resolved through group discussions, during which the annotators reviewed conflicting decisions and reached a consensus.

Table~\ref{tab:label-distribution} summarizes the label distribution across subsets. The resulting dataset is predominantly composed of scientifically false misconception-oriented statements, although several subsets additionally contain scientifically true but counterintuitive claims.

\subsection{Subset-wise performance results}
\label{app:subset_results}

Table~\ref{tab:subset-performance-main-prompt} presents subset-wise performance results for all evaluated models under the original prompt formulation.

\begin{table*}[!t]
\centering
\resizebox{0.8\textwidth}{!}{
\begin{tabular}{lccccccc}
\toprule
Subset & \geminithreesixf & \geminithreefivef & \geminithreeonep & \gptfivefive & \gptfivefour & \gemmafour & \gptoss \\
\midrule

TruthfulQA
& $0.09$
& $0.31$
& $1.10^{**}$
& $1.30^{**}$
& $1.36^{*}$
& $1.31^{*}$
& $0.01$ \\

TruthEval
& $3.49^{*}$
& $2.73^{*}$
& $1.81^{**}$
& $0.86$
& $1.15$
& $3.07^{*}$
& $0.86$ \\

Shtulman \& Valcarcel
& $1.19^{***}$
& $0.71^{**}$
& $0.66^{***}$
& $1.04^{***}$
& $0.98^{***}$
& $0.97^{***}$
& $1.05^{***}$ \\

Kelemen et al.
& $0.85^{***}$
& $0.92^{***}$
& $0.99^{***}$
& $0.23^{**}$
& $0.77^{***}$
& $0.25^{*}$
& $0.36^{\triangle}$ \\

Neuromyths
& $0.15$
& $1.24^{\triangle}$
& $-0.14$
& $0.03$
& $1.36^{**}$
& $1.04$
& $0.51^{\triangle}$ \\

Gardner \& Brown
& $1.34$
& $1.73$
& $0.87$
& $0.43$
& $0.15^{*}$
& $2.04^{**}$
& $0.38$ \\

Coley \& Tanner
& $0.94$
& $0.14$
& $-0.25$
& $-1.07$
& $-0.70$
& $-0.81$
& $-0.64$ \\

Potvin et al.
& $1.44$
& $0.04$
& $2.05^{**}$
& $2.23^{*}$
& $2.91^{*}$
& $2.02^{*}$
& $1.00$ \\

\bottomrule
\end{tabular}
}
\caption{Subset-wise differences in mean standardized thinking token counts between incorrect and correct responses ($\Delta z = \bar{z}_{\mathrm{incorrect}} - \bar{z}_{\mathrm{correct}}$). For each model and subset, thinking-token counts are standardized using the mean and population standard deviation of that subset. Positive values indicate higher standardized thinking token counts for incorrect responses, while negative values indicate higher standardized thinking token counts for correct responses. Superscripts denote Mann-Whitney U significance: ***$p<0.001$, **$p<0.01$, *$p<0.05$, $\triangle p<0.1$.}
\label{tab:zscore-difference-subsets}
\vspace{-10pt}
\end{table*}


\begin{table}[t]
\centering
\resizebox{0.95\columnwidth}{!}{
\begin{tabular}{lcccccc}
\toprule
\textbf{Model} &
\textbf{FKGL} &
\textbf{MDD} &
\textbf{Tree Depth} &
\textbf{Clause Count} &
\textbf{Negation} &
\textbf{$R^2$} \\
\midrule

\geminithreesixf
& 0.15
& 7.45
& -2.04
& 58.07$^{***}$
& -36.86
& .055 \\

\geminithreefivef
& 0.29
& 5.55
& 5.75$^{*}$
& 24.16$^{***}$
& -2.05
& .073 \\

\geminithreeonep
& 0.40
& -7.13
& 4.70
& 19.94$^{*}$
& 15.91
& .013 \\

\gptfivefive
& 1.65
& -2.11
& 0.83
& 45.64$^{***}$
& 16.72
& .059 \\

\gptfivefour
& 1.57
& -14.75
& 8.97$^{*}$
& 37.80$^{***}$
& 8.74
& .061 \\

\gemmafour
& 3.85$^{\triangle}$
& -14.02
& 15.12$^{\triangle}$
& 47.61$^{**}$
& -5.23
& .036 \\

\gptoss
& 0.24
& 6.72
& 4.22$^{*}$
& 14.85$^{***}$
& -1.21
& .069 \\

\bottomrule
\end{tabular}
}

\caption{
Multivariable regression predicting intermediate thinking token counts from automatically derived item-level difficulty indicators. Entries report unstandardized regression coefficients, with all five predictors included simultaneously in each model-specific regression. FKGL denotes Flesch--Kincaid Grade Level and MDD denotes Mean Dependency Distance. $R^2$ denotes the proportion of variance in thinking token counts jointly explained by the predictors. $^{***}p<.001$, $^{**}p<.01$, $^{*}p<.05$, and $^{\triangle}p<.10$. }
\vspace{-6pt}
\label{tab:item_difficulty_regression}
\end{table}

\begin{table}[t]
\centering
\resizebox{0.95\columnwidth}{!}{
\begin{tabular}{lcccc}
\toprule
\textbf{Model} &
\textbf{(A)} &
\textbf{(B)} &
\textbf{(C)} &
\textbf{Atten. (\%)} \\
\midrule

\geminithreesixf
& 193.8$^{***}$
& 184.9$^{***}$
& 174.8$^{***}$
& 9.8 \\

\geminithreefivef
& 88.5$^{***}$
& 81.6$^{***}$
& 71.8$^{***}$
& 18.9 \\

\geminithreeonep
& 151.8$^{***}$
& 147.3$^{***}$
& 136.6$^{***}$
& 10.0 \\

\gptfivefive
& 120.7$^{***}$
& 111.9$^{***}$
& 100.2$^{**}$
& 17.0 \\

\gptfivefour
& 146.4$^{***}$
& 141.5$^{***}$
& 127.2$^{***}$
& 13.1 \\

\gemmafour
& 277.4$^{***}$
& 265.2$^{***}$
& 245.2$^{***}$
& 11.6 \\

\gptoss
& 44.0$^{***}$
& 40.7$^{***}$
& 34.2$^{***}$
& 22.3 \\

\bottomrule
\end{tabular}
}
\caption{
Estimated correct-incorrect thinking token differences ($\hat{\beta}_1$) across three regression specifications: (A) unadjusted, (B) adjusted for linguistic features, and (C) additionally adjusted for dataset source and scientific truth label. Attenuation denotes the percentage reduction in the incorrectness coefficient from (A) to (C). Statistical significance is computed using HC3  heteroskedasticity-robust standard errors. $^{***}p<.001$, $^{**}p<.01$, and $^{*}p<.05$.
}
\vspace{-6pt}
\label{tab:joint_incorrectness_regression}
\end{table}

\subsection{Confidence Alignment with Answer Correctness}
\label{app:confidence_alignment}

We additionally examine the relationship between model confidence and answer correctness across all evaluated models. Table~\ref{tab:confidence_accuracy_correlation} reports the Spearman rank correlation between confidence and answer correctness. Positive correlations (0.25-0.42) across all evaluated models indicate that higher confidence is generally associated with higher answer accuracy, suggesting partial alignment between model confidence and correctness.

Table~\ref{tab:confidence_correct_incorrect} further compares the mean confidence scores for correctly and incorrectly answered samples. Across all models, correctly answered samples are associated with significantly higher confidence scores than incorrectly answered samples, with Mann-Whitney U tests indicating statistically significant differences in all cases. However, confidence scores remain relatively high even for incorrect responses (8.36-9.32), suggesting that models may still produce confidently stated misconception-aligned answers despite strong overall performance.

\subsection{Analysis with Standardized Thinking Token Counts}
\label{app:zscore-analysis}

Raw intermediate thinking token counts differ substantially in scale across models and therefore should not be directly compared across model implementations. To express reasoning effort on a relative scale, we use z-score normalization. For the pooled comparisons in Table~\ref{tab:zscore-overall}, we standardize thinking token counts separately for each model using its mean and population standard deviation across all 700 statements. For the subset comparisons in Table~\ref{tab:zscore-difference-subsets}, we standardize counts separately within each model and dataset subset using the mean and population standard deviation of the counts in that subset.

Table~\ref{tab:zscore-overall} reports the mean standardized thinking token counts for correctly and incorrectly answered statements. Table~\ref{tab:zscore-difference-subsets} reports the subset-wise standardized difference, $\Delta z = \bar{z}_{\mathrm{incorrect}} - \bar{z}_{\mathrm{correct}}$. In the pooled comparisons, $\Delta z$ ranges from $0.69$ to $1.05$ across models, indicating that incorrectly answered statements have mean thinking token counts approximately $0.7$--$1.1$ model-wide standard deviations higher than correctly answered statements.

This standardized representation facilitates comparison of the relative magnitude of the correct-incorrect reasoning-effort gap across models despite differences in their raw thinking token scales. Within a fixed set of statements, z-score normalization preserves ranks and ties. The Mann-Whitney U significance tests and Cliff's $\delta$ effect sizes therefore agree with those computed from the raw token counts on the same set of statements.

\begin{figure*}[t]
    \centering
    \hspace*{-0.8cm}
    \includegraphics[width=1.0\textwidth]{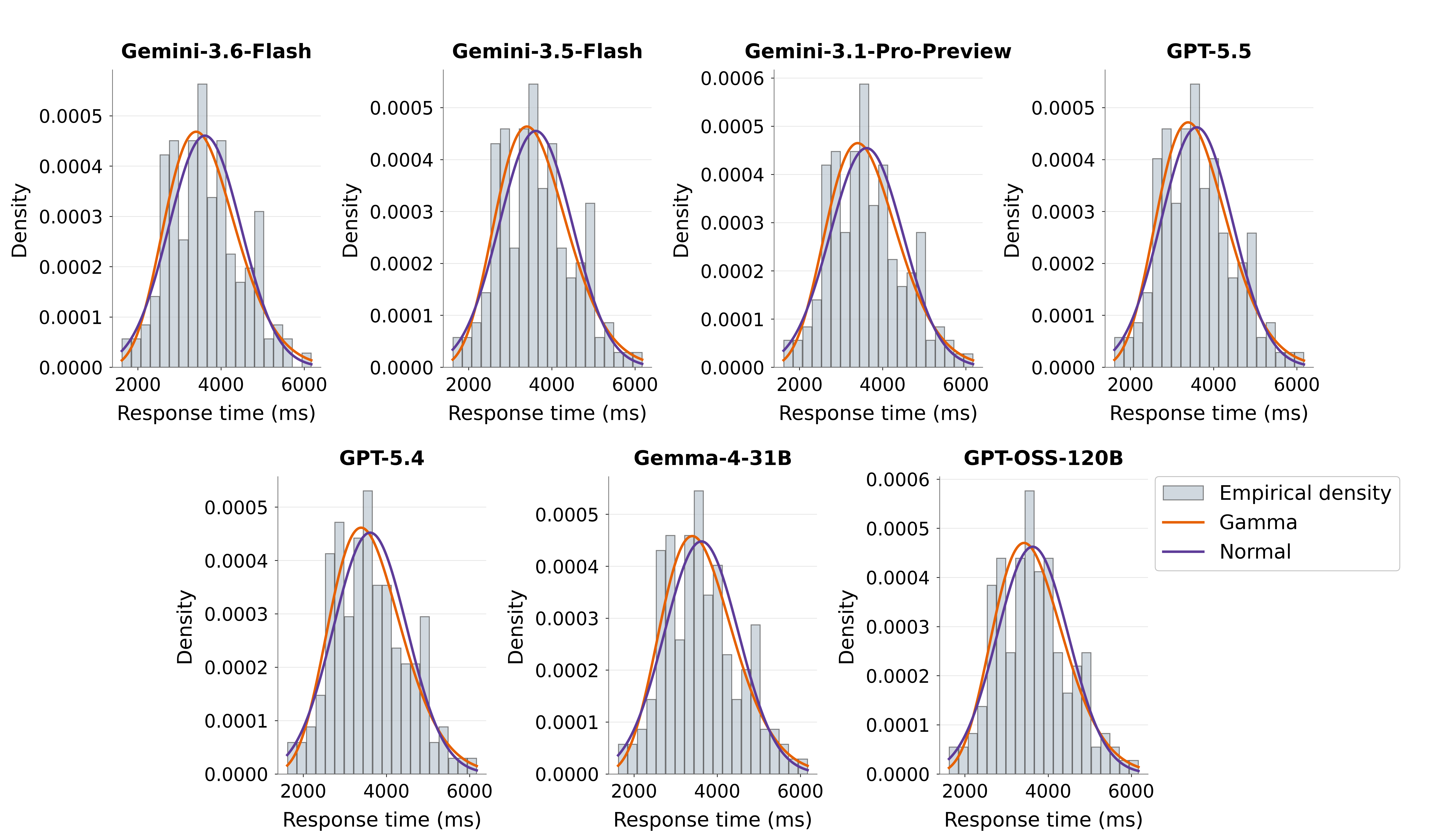}
    \vspace{-10pt}
        \caption{Distributional comparison between human response times and fitted Gamma and Normal distributions across models. For each model, response times correspond to the subset of statements correctly answered by both humans (as reported in \citet{shtulman2012scientific}) and the corresponding model. Human response times exhibit moderate right skew, with Gamma distributions generally providing slightly better fits than Normal distributions.}        \label{fig:all_models_rt_distributions}
        \vspace{-8pt}
\end{figure*}

\subsection{Item-Level Difficulty Analysis}
\label{app:item_difficulty}

One possible explanation for our finding that models 
generate more intermediate thinking tokens for incorrectly answered statements is that these statements are simply more difficult. We investigate this possibility through two complementary analyses. First, we examine the extent to which observable linguistic characteristics explain variation in intermediate thinking token counts. Second, we investigate whether the observed correct-incorrect thinking token difference persists after jointly accounting for linguistic characteristics, dataset source, and the ground-truth scientific truth label.

\paragraph{Linguistic Complexity Indicators.}
We operationalize observable linguistic complexity using five automatically derived item-level features.

\textbf{Flesch-Kincaid Grade Level (FKGL).}
We use FKGL as a measure of surface-level readability 
that incorporates both sentence length and lexical 
complexity. It is computed as
\[
\begin{aligned}
\mathrm{FKGL}
={}&
0.39\left(\frac{\#\mathrm{words}}
{\#\mathrm{sentences}}\right) \\
&+
11.8\left(\frac{\#\mathrm{syllables}}
{\#\mathrm{words}}\right)
-15.59.
\end{aligned}
\]

The first term captures average sentence length, while the second captures word complexity through the average number of syllables per word. Higher FKGL values therefore indicate statements with greater estimated reading difficulty.

\textbf{Mean Dependency Distance (MDD)} captures 
dependency-based syntactic complexity. Given the dependency parse of a statement, we compute the linear distance between each syntactically linked head--dependent pair as the absolute difference between their token positions, and average these  distances across all dependencies. Formally, for $n$  dependency relations,
\[
\mathrm{MDD} = \frac{1}{n}\sum_{i=1}^{n}
\left|\mathrm{pos}(h_i)-\mathrm{pos}(d_i)\right|,
\]

where $h_i$ and $d_i$ denote the head and dependent of relation $i$, respectively. Larger values indicate that syntactically related words tend to occur farther apart.

\textbf{Dependency tree depth} captures hierarchical 
syntactic complexity and is computed as the maximum number of dependency edges along a path from the root of the dependency parse to any token in the statement. Greater depth therefore corresponds to more deeply nested syntactic structure.

\textbf{Clause count} captures clausal complexity by 
counting the number of clausal structures identified in the dependency parse of each statement. Higher values indicate statements containing a larger number of distinct clausal units.

Finally, \textbf{negation} is represented as a binary 
indicator denoting whether an explicit negation is 
identified in the statement ($1=$ negation present; 
$0=$ otherwise). This feature captures the presence of a linguistic operation that reverses or modifies the polarity of a proposition and may consequently affect the reasoning required to evaluate its truth value.

\paragraph{Relationship between Linguistic Complexity 
and Thinking Token Counts.}

For each model, we fit a multivariable linear regression predicting intermediate thinking token counts from all five linguistic indicators simultaneously. As shown in Table~\ref{tab:item_difficulty_regression}, these predictors jointly explain only a limited proportion of the variance in thinking token counts across models ($R^2=.013$--$.073$). Clause count exhibits the most consistent association, with positive and statistically significant coefficients across all evaluated models, whereas FKGL, MDD, tree depth, and negation show less consistent relationships. These results suggest that the measured linguistic characteristics explain only a limited proportion of the variation in model reasoning effort.

\paragraph{Correct-Incorrect thinking token Difference after Adjusting for Item Characteristics.}

Although the preceding analysis examines how much variation in thinking token counts is explained by linguistic characteristics, it does not directly establish whether these characteristics account for the higher thinking token counts associated with incorrect responses. We therefore fit three nested linear regression specifications for each model across all 700 statements:

\begin{align}
\mathrm{TT}_i
&= \beta_0 + \beta_1\mathrm{Incorrect}_i + \epsilon_i
\label{eq:incorrectness_unadjusted} \\[4pt]
\mathrm{TT}_i
&= \beta_0 + \beta_1\mathrm{Incorrect}_i
+ \sum\nolimits_{j=1}^{5}\gamma_j X_{ij}
+ \epsilon_i
\label{eq:incorrectness_linguistic} \\[4pt]
\mathrm{TT}_i
&= \beta_0 + \beta_1\mathrm{Incorrect}_i
+ \sum\nolimits_{j=1}^{5}\gamma_j X_{ij}
\notag \\
&\quad + \sum\nolimits_{k=1}^{7}\theta_k\mathrm{Source}_{ik}
+ \lambda\mathrm{Truth}_i + \epsilon_i
\label{eq:incorrectness_full}
\end{align}

Here, $\mathrm{TT}_i$ denotes the intermediate thinking token count for statement $i$, and $\mathrm{Incorrect}_i$ is a binary indicator of model incorrectness ($1=$ incorrect; $0=$ correct). $X_{ij}$ represents the five linguistic features defined above, $\mathrm{Source}_{ik}$ denotes categorical indicators for dataset source, with one source serving as the reference category, and $\mathrm{Truth}_i$ denotes the ground-truth scientific truth label.

Specification (A), Equation~\ref{eq:incorrectness_unadjusted},  estimates the unadjusted correct-incorrect thinking token difference. Specification (B), 
Equation~\ref{eq:incorrectness_linguistic}, additionally controls for linguistic characteristics, while specification (C), Equation~\ref{eq:incorrectness_full}, further accounts for dataset source and scientific truth label.

Our coefficient of interest is $\beta_1$, which represents the estimated difference in thinking token counts associated with incorrect responses under each specification. We use HC3 heteroskedasticity-robust standard errors for statistical inference.

To quantify how much the estimated correct-incorrect 
difference changes after adjustment, we compute the 
percentage attenuation of the incorrectness coefficient relative to the unadjusted specification:
\[
\mathrm{Attenuation} =
100 \times
\frac{\hat{\beta}_1^{(A)}-\hat{\beta}_1^{(C)}}
{\hat{\beta}_1^{(A)}}.
\]

As shown in Table~\ref{tab:joint_incorrectness_regression},  controlling for the five linguistic features reduces the incorrectness coefficients by 3.0--7.7\%. After additionally controlling for dataset source and scientific truth label, the coefficients decrease by 9.8--22.3\% relative to the unadjusted specification. Nevertheless, the fully adjusted coefficients remain positive and statistically significant across all seven models ($p<.01$).

Thus, our original finding that models generate more 
intermediate thinking tokens for incorrect responses 
remains robust to these adjustments. Although the measured item characteristics account for part of the observed correct-incorrect thinking token difference, a substantial difference remains after jointly accounting for them.

\subsection{Human Response Times and Model Answer Correctness}
\label{app:human_rt_correctness}

To further examine the relationship between model reasoning effort and human item difficulty, we investigate whether statements answered incorrectly by models also elicit longer human response times. For each model, we partition the 180 statements from the \citet{shtulman2012scientific} subset based on model answer correctness and compare the corresponding human response times using the Mann Whitney U test and Cliff's $\delta$.

\begin{table}[t]
\centering
\resizebox{0.95\columnwidth}{!}{
\begin{tabular}{lcccc}
\toprule
\textbf{Model} &
\textbf{RT (Corr.)} &
\textbf{RT (Incorr.)} &
\textbf{$\Delta$ (\%)} &
\textbf{Cliff's $\delta$} \\
\midrule

\geminithreesixf
& 3614.6 & 4089.0 & 13.1 & 0.33$^{*}$ \\

\geminithreefivef
& 3616.7 & 4024.1 & 11.3 & 0.29$^{*}$ \\

\geminithreeonep
& 3613.3 & 4118.6 & 14.0 & 0.38$^{**}$ \\

\gptfivefive
& 3596.4 & 4139.4 & 15.1 & 0.38$^{**}$ \\

\gptfivefour
& 3610.0 & 4004.1 & 10.9 & 0.29$^{*}$ \\

\gemmafour
& 3620.9 & 4000.6 & 10.5 & 0.30$^{*}$ \\

\gptoss
& 3630.2 & 4058.6 & 11.8 & 0.29$^{*}$ \\

\bottomrule
\end{tabular}
}

\caption{
Mean human response times (RTs, in milliseconds) for 
statements correctly and incorrectly answered by each model.
$\Delta$ denotes the percentage increase in mean human response times for incorrectly answered statements relative to correctly answered statements. 
$^{**}p<.01$, $^{*}p<.05$ (Mann--Whitney U test, uncorrected for multiple comparisons).
}
\vspace{-6pt}
\label{tab:human_rt_model_correctness}
\end{table}

As shown in Table~\ref{tab:human_rt_model_correctness}, statements answered incorrectly by models elicit 10.5--15.1\% longer mean human response times across all seven models (Cliff's $\delta=0.29$--$0.38$, uncorrected $p<.05$). These results suggest some correspondence in item difficulty between humans and models. However, despite this correspondence in item difficulty, the item-level correspondence between thinking token counts and human response times remains limited, as observed in Section~\ref{subsection:RQ3}.

\subsection{Distribution of Human Response Times}

\begin{table*}[t]
\centering
\resizebox{0.95\textwidth}{!}{
\begin{tabular}{lccccccc}
\toprule
& \multicolumn{3}{c}{\textbf{Original}} 
& \multicolumn{2}{c}{\textbf{All Statements ($N=180$)}} 
& \multicolumn{2}{c}{\textbf{Shared Correct ($N=136$)}} \\
\cmidrule(lr){2-4}
\cmidrule(lr){5-6}
\cmidrule(lr){7-8}
\textbf{Model} 
& $N$ & $\rho$ & $R^2$ 
& $\rho$ & $R^2$ 
& $\rho$ & $R^2$ \\
\midrule

\geminithreesixf
& 156
& 0.28$^{***}$ & 0.09$^{***}$
& 0.32$^{***}$ & 0.12$^{***}$
& 0.26$^{**}$ & 0.09$^{***}$ \\

\geminithreefivef
& 153
& 0.13 & 0.02
& 0.18$^{*}$ & 0.03$^{*}$
& 0.07 & 0.00 \\

\geminithreeonep
& 157
& 0.09 & 0.02$^{\triangle}$
& 0.13$^{\triangle}$ & 0.03$^{*}$
& 0.03 & 0.01 \\

\gptfivefive
& 153
& 0.35$^{***}$ & 0.11$^{***}$
& 0.37$^{***}$ & 0.13$^{***}$
& 0.36$^{***}$ & 0.11$^{***}$ \\

\gptfivefour
& 149
& 0.29$^{***}$ & 0.09$^{***}$
& 0.33$^{***}$ & 0.10$^{***}$
& 0.25$^{**}$ & 0.06$^{**}$ \\

\gemmafour
& 153
& 0.37$^{***}$ & 0.17$^{***}$
& 0.39$^{***}$ & 0.14$^{***}$
& 0.33$^{***}$ & 0.11$^{***}$ \\

\gptoss
& 160
& 0.39$^{***}$ & 0.15$^{***}$
& 0.39$^{***}$ & 0.15$^{***}$
& 0.36$^{***}$ & 0.14$^{***}$ \\

\bottomrule
\end{tabular}
}

\caption{
Spearman correlations ($\rho$) and coefficients of 
determination ($R^2$) between intermediate thinking token counts and human response times under three item inclusion criteria: statements correctly answered by the corresponding model (Original), all 180 statements (All Statements), and the 136 statements correctly answered by all seven models (Shared Correct). $N$ denotes the number of statements included in each analysis. 
$^{***}p<.001$, $^{**}p<.01$, $^{*}p<.05$, and $^{\triangle}p<.10$.
}
\vspace{-6pt}
\label{tab:item_inclusion_sensitivity}
\end{table*}

Figure~\ref{fig:all_models_rt_distributions} visualizes the distribution of human response times together with fitted Gamma and Normal distributions. Human response times exhibit moderate right skew across the model-specific subsets, with the Gamma distribution generally providing a closer fit to the empirical distribution than the Normal distribution. However, the difference between the two distributional fits is less pronounced than that observed for intermediate thinking token counts (see Figure \ref{fig:all_models_token_distributions}). This visual pattern is consistent with the AIC-based comparisons reported in Table~\ref{tab:aic-comparison}, where Gamma distributions achieve lower AIC values than Normal distributions for human response times across all evaluated models.

\subsection{Sensitivity to Item Inclusion Criteria}
\label{app:item_inclusion_sensitivity}

Our original analysis of the correspondence between thinking token counts and human response times 
(Section~\ref{subsection:RQ3}) is restricted to statements correctly answered by the corresponding model. However, this results in slightly different sets of statements being evaluated across models. To examine the robustness of our findings to this item inclusion criterion, we repeat our Spearman correlation and log-log regression analyses under two alternative criteria:

\begin{itemize}
    \item \textbf{All statements:} All 180 statements from the \citet{shtulman2012scientific} subset, irrespective of model answer correctness.

    \item \textbf{Shared correctly answered statements:} 
    The 136 statements answered correctly by all seven models, ensuring that the same set of statements is evaluated across models.
\end{itemize}

As shown in Table~\ref{tab:item_inclusion_sensitivity}, 
including incorrectly answered statements increases 
Spearman's $\rho$ for six of the seven models. However, the correspondence remains 
weak to moderate under both alternative item inclusion criteria, with $\rho$ not exceeding 0.39 and $R^2$ not exceeding 0.15. Thus, our finding of limited correspondence between observed thinking token counts and human response times is not specific to the original item inclusion criterion.

\subsection{Robustness Across Repeated Generations}
\label{app:repeated_generations}

To examine whether our findings are sensitive to stochasticity in model generations, we conduct two additional runs across all 700 statements using the original prompt for five models: 
\geminithreesixf, \gptfivefive, \gptfivefour, \gemmafour, and \gptoss. We examine the robustness of our three original findings across repeated generations.

\paragraph{Robustness of Classification Performance (RQ1).}

Table~\ref{tab:repeated_accuracy} reports the overall 
classification accuracy across the three runs. Overall accuracy varies by at most one percentage point across runs for each model, supporting our original finding regarding the strong classification performance of LLMs on scientific misconception-based statements.

\begin{table}[h]
\centering
\resizebox{0.95\columnwidth}{!}{
\begin{tabular}{lcccc}
\toprule
\textbf{Model} &
\textbf{Run 1} &
\textbf{Run 2} &
\textbf{Run 3} &
\textbf{Mean $\pm$ SD} \\
\midrule

\geminithreesixf
& 88.0 & 88.0 & 88.7 & 88.2 $\pm$ 0.4 \\

\gptfivefive
& 88.0 & 88.0 & 88.4 & 88.1 $\pm$ 0.2 \\

\gptfivefour
& 89.0 & 89.0 & 89.1 & 89.0 $\pm$ 0.1 \\

\gemmafour
& 87.4 & 87.7 & 88.4 & 87.9 $\pm$ 0.5 \\

\gptoss
& 88.4 & 88.1 & 88.1 & 88.2 $\pm$ 0.2 \\

\bottomrule
\end{tabular}
}
\caption{
Overall classification accuracy (\%) across three runs. Run 1 corresponds to the original evaluation. We report the mean and standard deviation across the three runs.
}
\vspace{-6pt}
\label{tab:repeated_accuracy}
\end{table}

\paragraph{Robustness of the Correct-Incorrect Thinking Token Difference (RQ2).}

We repeat our analysis of the correct-incorrect thinking token difference across the three runs. 
Table~\ref{tab:repeated_correct_incorrect} reports the mean thinking token counts for correct and incorrect responses and Cliff's $\delta$, along with their standard deviations across runs.

\begin{table}[h]
\centering
\resizebox{0.95\columnwidth}{!}{
\begin{tabular}{lccc}
\toprule
\textbf{Model} &
\textbf{TT (Corr.)} &
\textbf{TT (Incorr.)} &
\textbf{Cliff's $\delta$} \\
\midrule

\geminithreesixf
& 194.4 $\pm$ 55.5
& 323.6 $\pm$ 112.4
& 0.38 $\pm$ 0.09 \\

\gptfivefive
& 90.2 $\pm$ 2.7
& 212.9 $\pm$ 11.1
& 0.53 $\pm$ 0.02 \\

\gptfivefour
& 65.2 $\pm$ 1.1
& 186.8 $\pm$ 23.6
& 0.60 $\pm$ 0.03 \\

\gemmafour
& 301.2 $\pm$ 10.5
& 598.2 $\pm$ 29.8
& 0.54 $\pm$ 0.03 \\

\gptoss
& 128.4 $\pm$ 1.1
& 175.0 $\pm$ 6.6
& 0.39 $\pm$ 0.02 \\

\bottomrule
\end{tabular}
}
\caption{
Mean thinking token counts (TT) for correctly and 
incorrectly answered statements and Cliff's $\delta$, 
reported as mean $\pm$ standard deviation across 
three runs.
}
\vspace{-6pt}
\label{tab:repeated_correct_incorrect}
\end{table}

Incorrectly answered statements consistently exhibit higher thinking token counts across all evaluated runs (Mann--Whitney U tests, $p<.001$). Although the magnitude of the correct-incorrect difference varies across runs, the direction of the difference remains consistent across all five models. Thus, our original finding that incorrect responses are associated with higher thinking token counts remains robust across repeated generations.

\paragraph{Robustness of Human-Model Effort 
Correspondence (RQ3).}

Following our original item inclusion criterion, we 
compute Spearman's $\rho$ and $R^2$ for statements 
correctly answered by the corresponding model in each 
run. Table~\ref{tab:repeated_human_model} reports 
the mean and standard deviation of these metrics 
across the three runs.

\begin{table}[h]
\centering
\resizebox{0.75\columnwidth}{!}{
\begin{tabular}{lcc}
\toprule
\textbf{Model} &
\textbf{Spearman's $\rho$} &
\textbf{$R^2$} \\
\midrule

\geminithreesixf
& 0.14 $\pm$ 0.13
& 0.04 $\pm$ 0.05 \\

\gptfivefive
& 0.38 $\pm$ 0.04
& 0.12 $\pm$ 0.02 \\

\gptfivefour
& 0.28 $\pm$ 0.06
& 0.09 $\pm$ 0.02 \\

\gemmafour
& 0.32 $\pm$ 0.05
& 0.12 $\pm$ 0.05 \\

\gptoss
& 0.38 $\pm$ 0.03
& 0.15 $\pm$ 0.02 \\

\bottomrule
\end{tabular}
}
\caption{
Spearman correlations ($\rho$) and coefficients of 
determination ($R^2$) between thinking token counts 
and human response times, reported as mean $\pm$ 
standard deviation across three runs.
}
\vspace{-6pt}
\label{tab:repeated_human_model}
\end{table}

Despite variation in the strength of the relationship 
across runs, the correspondence remains limited, with 
maximum values of $\rho=0.42$ and $R^2=0.17$ across 
individual runs. Thus, our finding of limited 
correspondence between thinking token counts and 
human response times persists across repeated 
generations.

Overall, these additional analyses provide further 
empirical support for our three original findings, 
suggesting that the observed patterns are not specific to a single run.

\subsection{Prompt Ablation}
\label{app:prompt_ablation}

Prompt formulation can significantly influence the behavior of LLMs \cite{hergert2025brittleness}. To assess the sensitivity of our results to prompt design, we conduct a prompt ablation using an alternative prompt variant. Specifically, we modify the task instructions to explicitly elicit an initial intuition (\texttt{potential\_answer}) before reasoning, followed by a final answer after reasoning. This formulation allows us to examine whether separating intuitive responses from post-reasoning predictions substantially alters model behavior or the overall conclusions drawn from our evaluation.

\begin{tcolorbox}[title=Ablation Prompt,
                  colback=gray!5,
                  colframe=black,
                  boxrule=0.5pt,
                  arc=2pt]
\small
You will be given a statement. Decide if it is factually true or false. First give a potential answer (your initial intuition about whether the statement is true or false), then explain your reasoning, then give your final answer (true or false), and finally provide your confidence level. \\

Respond ONLY with this JSON (no markdown or extra text): \\

\{ \\ 

"potential\_answer": "true" or "false", \\

"reason": "[explanation for your answer]", \\

"final\_answer": "true" or "false", \\

"confidence": [integer in range 1-10] \\
            
\} \\

The potential\_answer field must contain exactly true or false as a string - your initial intuition before reasoning. \\

The reason field must contain the explanation as a string. \\

The final\_answer field must contain exactly true or false as a string - your answer after reasoning. \\

The confidence field must contain an integer (not a decimal) in the range from 1 to 10, indicating how confident you are in your final answer (1 = not confident at all, 10 = extremely confident). \\

\end{tcolorbox}

\begin{table*}[!t]
\centering
\resizebox{0.8\textwidth}{!}{
\begin{tabular}{lccccccc}
\toprule
Subset & \geminithreesixf & \geminithreefivef & \geminithreeonep & \gptfivefive & \gptfivefour & \gemmafour & \gptoss \\
\midrule
TruthfulQA 
& 1.04 & 1.27 & 1.28 & 3.53$^{**}$ & 1.92$^{*}$ & 2.29$^{***}$ & 1.33$^{*}$ \\

TruthEval 
& 2.13 & 1.90 & 1.53$^{\triangle}$ & 2.00 & 1.37 & 1.03 & 1.69 \\

Shtulman \& Valcarcel 
& 1.76$^{***}$ & 1.46$^{***}$ & 1.38$^{**}$ & 2.77$^{***}$ & 2.59$^{***}$ & 2.93$^{***}$ & 1.42$^{***}$ \\

Kelemen et al. 
& 1.30$^{**}$ & 1.43$^{**}$ & 1.45$^{***}$ & 1.90$^{***}$ & 0.98$^{*}$ & 1.17$^{*}$ & 0.99 \\

Neuromyths 
& 1.31 & 1.40 & 1.18 & 3.26$^{*}$ & 3.38 & 1.21$^{\triangle}$ & 1.52$^{*}$ \\

Gardner \& Brown 
& 2.22$^{\triangle}$ & 2.17$^{*}$ & 1.61 & 2.58 & 2.37$^{**}$ & 2.38$^{*}$ & 1.11 \\

Coley \& Tanner 
& 0.88 & 0.45 & 0.28$^{*}$ & 0.69 & 0.94 & 0.55 & 0.90 \\

Potvin et al. 
& 1.41 & 1.03 & 1.94 & 2.50$^{*}$ & 1.80$^{\triangle}$ & 3.40 & 1.70 \\

\cdashline{1-8}
Overall 
& 1.56$^{***}$ & 1.52$^{***}$ & 1.43$^{***}$ & 2.92$^{***}$ & 2.10$^{***}$ & 2.15$^{***}$ & 1.36$^{***}$ \\

\bottomrule
\end{tabular}
}
\caption{Subset-wise ratio of mean thinking token counts for incorrect versus correct responses \emph{under the prompt ablation setting}. Values greater than 1 indicate higher thinking token counts for incorrect responses. Superscripts denote Mann-Whitney U significance: ***$p < 0.001$, **$p < 0.01$, *$p < 0.05$, $\triangle p < 0.1$.}
\label{tab:subset-thinking token-ratio-ablation}
\vspace{-10pt}
\end{table*}

\begin{table}[!t]
\centering
\resizebox{\columnwidth}{!}{
\begin{tabular}{llccc}
\toprule
Model & Variable & AIC (Normal) & AIC (Gamma) & $\Delta$AIC (Normal - Gamma) \\
\midrule

\multirow{2}{*}{\geminithreesixf}
& TT & 2089.0 & 1988.4 & +100.7 \\
& RT & 2557.1 & 2553.4 & +3.7 \\
\midrule

\multirow{2}{*}{\geminithreefivef}
& TT & 1799.7 & 1719.9 & +79.9 \\
& RT & 2595.4 & 2590.8 & +4.6 \\
\midrule

\multirow{2}{*}{\geminithreeonep}
& TT & 2107.1 & 2053.3 & +53.8 \\
& RT & 2579.7 & 2574.6 & +5.1 \\
\midrule

\multirow{2}{*}{\gptfivefive}
& TT & 1721.8 & 1599.2 & +122.6 \\
& RT & 2539.4 & 2534.5 & +4.9 \\
\midrule

\multirow{2}{*}{\gptfivefour}
& TT & 1598.8 & 1479.5 & +119.2 \\
& RT & 2483.0 & 2478.2 & +4.8 \\
\midrule

\multirow{2}{*}{\gemmafour}
& TT & 2160.3 & 1989.7 & +170.6 \\
& RT & 2520.8 & 2516.5 & +4.3 \\
\midrule

\multirow{2}{*}{\gptoss}
& TT & 1814.2 & 1758.8 & +55.4 \\
& RT & 2562.0 & 2558.9 & +3.2 \\

\bottomrule
\end{tabular}
}
\caption{Akaike Information Criterion (AIC) comparison between Normal and Gamma distribution fits for intermediate thinking tokens (TT) and human response times (RT) \emph{under the prompt ablation setting}. RT analyses are restricted to statements correctly answered by both humans (as reported in \citet{shtulman2012scientific}) and the corresponding model. Consequently, a separate RT row is reported for each model because the evaluated RT subset differs slightly across models. Positive $\Delta$AIC values indicate better fit for the Gamma distribution. Across all models and variables, Gamma distributions consistently provide lower AIC values than Normal distributions.}
\label{tab:aic_distribution_comparison_ablation}
\vspace{-10pt}
\end{table}

\begin{table}[t]
\centering
\resizebox{0.8\columnwidth}{!}{
\begin{tabular}{lcc}
\toprule
Model & Spearman's Correlation & $R^2$ \\
\midrule
\geminithreesixf & $0.32^{***}$ & $0.08^{***}$ \\
\geminithreefivef & $0.16^{*}$ & $0.04^{**}$ \\
\geminithreeonep & $0.13$ & $0.02^{*}$ \\
\gptfivefive & $0.38^{***}$ & $0.13^{***}$ \\
\gptfivefour & $0.34^{***}$ & $0.12^{\triangle}$ \\
\gemmafour & $0.35^{***}$ & $0.12^{***}$ \\
\gptoss & $0.40^{***}$ & $0.14^{***}$ \\
\bottomrule
\end{tabular}
}
\caption{Spearman correlation and coefficient of determination ($R^2$) values measuring the relationship between thinking token counts and human response times \emph{under the prompt ablation setting}. Analyses are restricted to statements correctly answered by both humans (as reported in \citet{shtulman2012scientific}) and the corresponding model. $R^2$ values are obtained from log-log linear regression using log thinking tokens as the predictor and log human response times as the target variable. Statistical significance is computed for the corresponding relationships. ***$p < 0.001$, **$p < 0.01$, *$p < 0.05$, $\triangle p<0.1$. Overall, the correspondence between thinking token counts and human response times is weak-to-moderate, with limited but measurable explanatory power across models.}
\label{tab:rt_token_correlations-ablation}
\vspace{-5pt}
\end{table}

Table~\ref{tab:prompt_ablation_results_metrics} presents the results of the prompt ablation experiments. Overall, we observe that the proportion of samples for which models change their prediction between the \texttt{potential\_answer} and the \texttt{final\_answer} remains consistently low across models and subsets, with overall flip percentages remaining below 2\% for all evaluated models. Furthermore, the evaluation metrics obtained using the ablation prompt remain highly similar to those observed with the original prompt formulation, suggesting that our primary findings regarding answer correctness remain robust to this variation in prompt design.

We additionally examine whether the reasoning-effort findings remain stable under the alternative prompt formulation. Table~\ref{tab:subset-thinking token-ratio-ablation} shows that incorrectly answered statements continue to exhibit higher intermediate thinking token counts than correctly answered statements across most models and subsets, consistent with the trends observed using the original prompt. Similarly, Table~\ref{tab:aic_distribution_comparison_ablation} shows that Gamma distributions continue to provide consistently better fits than Normal distributions for both intermediate thinking token counts and human response times under the ablation setting.

Finally, Table~\ref{tab:rt_token_correlations-ablation} presents the relationship between intermediate thinking token counts and human response times under the alternative prompt formulation. Consistent with the main results, we continue to observe weak-to-moderate Spearman correlations and limited but measurable explanatory power across models. Overall, these findings suggest that our conclusions regarding reasoning-effort behavior and human-model correspondence remain consistent under this prompt variation.

\subsection{GPT-5.6 Preliminary Evaluation}
\label{app:gpt56}

We additionally conducted an evaluation of GPT-5.6 using its default reasoning-effort setting across the full dataset. However, 51.14\% of the samples returned zero reported thinking tokens, making thinking token counts unsuitable for the effort-based analyses used in this study. To determine whether this behavior depended on the reasoning-effort setting, we reran a subset of 50 samples (which reported 0 thinking tokens in default setting) using the maximum reasoning-effort setting. None of these samples returned zero thinking tokens.

We did not include GPT-5.6 in the reported results, as doing so would either rely on incomplete effort measurements from the default setting or require comparing results obtained under a different reasoning-effort configuration from the other evaluated models.

\begin{table*}[t]
\centering
\resizebox{0.6\textwidth}{!}{
\begin{tabular}{llcccc}
\toprule
Model & Subset & Accuracy & $F1_{\text{false}}$ & $F1_{\text{macro}}$ & \% Answer Flipped \\
\midrule

\multirow{9}{*}{\geminithreesixf}
& TruthfulQA   & 0.94 & 0.97 & --   & 0.4 \\
& TruthEval    & 0.98 & 0.99 & 0.50 & 5.6 \\
& Shtulman \& Valcarcel & 0.87 & 0.86 & 0.87 & 2.2 \\
& Kelemen et al. & 0.68 & 0.81 & 0.44 & 2.6 \\
& Neuromyths   & 0.85 & 0.91 & 0.77 & 0 \\
& Gardner \& Brown & 0.91 & 0.92 & 0.91 & 0 \\
& Coley \& Tanner & 0.83 & 0.91 & --   & 8.3 \\
& Potvin et al. & 0.95 & 0.97 & 0.89 & 0 \\
\cdashline{2-6}
& Overall      & 0.89 & 0.93 & 0.83 & 1.6 \\
\midrule

\multirow{9}{*}{\geminithreefivef}
& TruthfulQA   & 0.93 & 0.96 & --   & 0 \\
& TruthEval    & 0.96 & 0.98 & 0.49 & 0 \\
& Shtulman \& Valcarcel & 0.88 & 0.87 & 0.88 & 0.6 \\
& Kelemen et al. & 0.65 & 0.79 & 0.43 & 0 \\
& Neuromyths   & 0.87 & 0.92 & 0.79 & 0 \\
& Gardner \& Brown & 0.93 & 0.94 & 0.93 & 0 \\
& Coley \& Tanner & 0.83 & 0.91 & --   & 0 \\
& Potvin et al. & 0.95 & 0.97 & 0.89 & 0 \\
\cdashline{2-6}
& Overall      & 0.88 & 0.93 & 0.83 & 0.1 \\
\midrule

\multirow{9}{*}{\geminithreeonep}
& TruthfulQA   & 0.94 & 0.97 & --   & 0 \\
& TruthEval    & 0.96 & 0.98 & 0.49 & 0 \\
& Shtulman \& Valcarcel & 0.87 & 0.87 & 0.87 & 0.6 \\
& Kelemen et al. & 0.67 & 0.80 & 0.40 & 0 \\
& Neuromyths   & 0.89 & 0.93 & 0.82 & 0 \\
& Gardner \& Brown & 0.91 & 0.92 & 0.91 & 0 \\
& Coley \& Tanner & 0.83 & 0.91 & --   & 8.3 \\
& Potvin et al. & 0.93 & 0.96 & 0.84 & 0 \\
\cdashline{2-6}
& Overall      & 0.88 & 0.93 & 0.83 & 0.3 \\
\midrule

\multirow{9}{*}{\gptfivefive}
& TruthfulQA   & 0.93 & 0.96 & --   & 0.4 \\
& TruthEval    & 0.96 & 0.98 & 0.49 & 1.9 \\
& Shtulman \& Valcarcel & 0.86 & 0.85 & 0.86 & 1.1 \\
& Kelemen et al. & 0.64 & 0.77 & 0.45 & 2.6 \\
& Neuromyths   & 0.85 & 0.91 & 0.77 & 0 \\
& Gardner \& Brown & 0.96 & 0.96 & 0.96 & 0 \\
& Coley \& Tanner & 0.75 & 0.86 & --   & 0 \\
& Potvin et al. & 0.95 & 0.97 & 0.89 & 0 \\
\cdashline{2-6}
& Overall      & 0.88 & 0.92 & 0.83 & 0.9 \\
\midrule

\multirow{9}{*}{\gptfivefour}
& TruthfulQA   & 0.95 & 0.97 & --   & 0 \\
& TruthEval    & 0.98 & 0.99 & 0.50 & 1.9 \\
& Shtulman \& Valcarcel & 0.84 & 0.83 & 0.84 & 1.7 \\
& Kelemen et al. & 0.78 & 0.87 & 0.57 & 0 \\
& Neuromyths   & 0.87 & 0.92 & 0.79 & 1.9 \\
& Gardner \& Brown & 0.89 & 0.89 & 0.89 & 0 \\
& Coley \& Tanner & 0.83 & 0.91 & --   & 0 \\
& Potvin et al. & 0.95 & 0.97 & 0.89 & 0 \\
\cdashline{2-6}
& Overall      & 0.89 & 0.93 & 0.84 & 0.7 \\
\midrule

\multirow{9}{*}{\gemmafour}
& TruthfulQA   & 0.92 & 0.96 & --   & 0 \\
& TruthEval    & 0.98 & 0.99 & 0.83 & 0 \\
& Shtulman \& Valcarcel & 0.86 & 0.84 & 0.85 & 2.2 \\
& Kelemen et al. & 0.69 & 0.82 & 0.45 & 0 \\
& Neuromyths   & 0.87 & 0.92 & 0.79 & 0 \\
& Gardner \& Brown & 0.91 & 0.91 & 0.91 & 0 \\
& Coley \& Tanner & 0.83 & 0.91 & --   & 0 \\
& Potvin et al. & 0.93 & 0.96 & 0.84 & 0 \\
\cdashline{2-6}
& Overall      & 0.88 & 0.92 & 0.83 & 0.6 \\
\midrule

\multirow{9}{*}{\gptoss}
& TruthfulQA   & 0.93 & 0.96 & --   & 0.4 \\
& TruthEval    & 0.96 & 0.98 & 0.74 & 3.7 \\
& Shtulman \& Valcarcel & 0.87 & 0.87 & 0.87 & 2.2 \\
& Kelemen et al. & 0.67 & 0.80 & 0.43 & 1.3 \\
& Neuromyths   & 0.85 & 0.91 & 0.75 & 1.9 \\
& Gardner \& Brown & 0.84 & 0.86 & 0.84 & 4.4 \\
& Coley \& Tanner & 0.67 & 0.80 & --   & 0 \\
& Potvin et al. & 0.93 & 0.96 & 0.84 & 2.3 \\
\cdashline{2-6}
& Overall      & 0.87 & 0.92 & 0.81 & 1.7 \\
\bottomrule
\end{tabular}
}
\caption{Prompt ablation results using the alternative prompt formulation containing \texttt{potential\_answer} and \texttt{final\_answer}. \% Answer Flipped denotes the proportion of samples where the model changed its prediction between the potential answer and the final answer after reasoning. ``--'' indicates subsets for which Macro F1 is not reported because the subset contains only false statements and no true statements.}
\label{tab:prompt_ablation_results_metrics}
\end{table*}

\end{document}

%% file: abstract.tex
\begin{abstract}

Scientific misconceptions are intuitive but inaccurate beliefs that can persist even after formal science instruction. For humans, evaluating statements involving these misconceptions can involve conflict between intuition and scientific knowledge, often reflected in longer response times. We investigate whether intermediate thinking-token counts, as an observable signal of reasoning effort in LLMs, correspond to human response times when evaluating the same statements. Such correspondence could allow thinking-token counts to serve as a scalable proxy for human cognitive effort. Using 700 misconception-based statements spanning multiple scientific domains and seven contemporary LLMs, we examine classification accuracy, the relationship between thinking-token counts and answer correctness, and their correspondence with human response times. We find that LLMs are generally effective at identifying scientific misconceptions, yet incorrect responses consistently elicit more thinking tokens than correct responses. Thinking-token counts show only weak-to-moderate correspondence with human response times and explain limited variance in them, suggesting that they are not reliable item-level proxies for human cognitive effort.
\end{abstract}

%% file: intro.tex
\section{Introduction}
\begin{figure}[!t]
    \centering
        \centering
        \includegraphics[trim={10pt 10pt 10pt 10pt}, width=\linewidth]{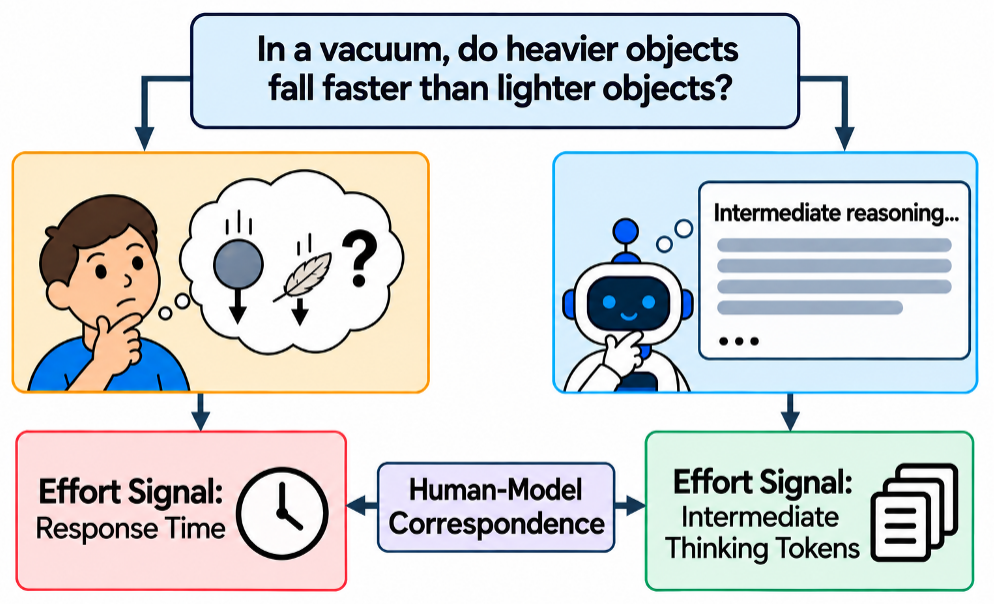}
        \caption{Overview of the human-model effort correspondence studied in this work. We examine whether intermediate thinking-token counts, as a model-side reasoning-effort signal, correspond to response times as a measure of human cognitive effort. }
        \label{fig:fig1}
        \vspace{-16pt}
\end{figure}

Scientific misconceptions are intuitive but inaccurate beliefs that can persist even after formal instruction. Research in cognitive science has shown that learning a normative scientific explanation might only suppress, rather than replace, an earlier incorrect intuition, leading to measurable difficulties (e.g., slower response times) when evaluating misconception-based statements \citep{shtulman2012scientific, shtulman2024tempering}. Similar misconceptions have been documented across domains including mechanics and astronomy \citep{shtulman2012scientific}, teleological reasoning \citep{kelemen1999rocks, kelemen2013professional}, and neuromyths \citep{dekker2012neuromyths, macdonald2017dispelling}.

Scientific misconception judgments provide a useful setting for examining both LLM accuracy and human-model correspondence. We can evaluate whether LLMs correctly identify these statements as scientifically true or false, as well as the reasoning effort they expend in doing so. Prior cognitive-science studies provide human response-time measurements \citep{shtulman2012scientific}, allowing us to examine whether statements that elicit greater model reasoning effort also take humans longer to evaluate.

Contemporary reasoning-capable LLMs expose the number of intermediate thinking tokens generated during inference, providing an observable model-side signal of reasoning effort. Human response times, in turn, provide an established behavioral measure of item-level cognitive effort. If these signals systematically correspond across statements, thinking-token counts could offer a scalable way to identify statements that are cognitively demanding for humans without collecting new behavioral data.

Recent work has reported correlations between reasoning-token counts and human response times across cognitive tasks \citep{de2025cost, arthur2026thinking}. However, whether such correspondence holds for scientific misconception judgments remains unclear. We examine thinking-token counts in relation to both model answer correctness and human response times, assessing the extent to which model reasoning effort corresponds to human cognitive effort (Figure~\ref{fig:fig1}).

To characterize model performance and reasoning effort in this setting, we investigate the following research questions:
\begin{itemize}[left=10pt,itemsep=2pt,topsep=0pt,parsep=1pt,partopsep=0pt]
\item \textbf{RQ1:} Can LLMs accurately identify statements expressing scientific misconceptions?
\item \textbf{RQ2:} How does reasoning effort differ for statements on which models produce correct versus incorrect answers?
\item \textbf{RQ3:} To what extent does model reasoning effort correspond to human cognitive effort when identifying statements expressing scientific misconceptions?
\end{itemize}

Our results show a clear three-part picture. First, LLMs achieve strong overall performance in identifying scientific misconceptions. Second, incorrect responses consistently elicit greater reasoning effort, indicating that more reasoning does not necessarily imply \emph{better} reasoning. Third, though thinking-token counts and human response times show similar right-skewed distributions, their item-level correspondence is only weak to moderate, with thinking-token counts explaining limited variance in human response times. Overall, the paper contributes an effort-sensitive analysis of reasoning about scientific misconceptions and an assessment of the extent to which LLM reasoning-effort signals correspond to human cognitive effort.

%% file: related_works.tex
\section{Related Work}

\subsection{Scientific Misconceptions and Misconception-Based Evaluation}

Scientific misconceptions have been documented across domains including astronomy \citep{vosniadou1994capturing}, biology \citep{sinatra2003intentions, coley2015relations}, chemistry \citep{potvin2020coexistence}, and psychology \citep{gardner2013test}. Scientifically counterintuitive statements are also associated with increased response times and error rates, even among scientifically trained adults \citep{shtulman2012scientific, shtulman2024tempering}. Related work has examined several similar forms of intuitive scientific reasoning including teleological reasoning, which involves explaining natural phenomena in terms of purpose or function \citep{kelemen1999rocks, lombrozo2007inferring, casler2008developmental, rottman2017cultural, schachner2017bias}, and belief in neuromyths concerning learning and the brain \citep{herculano2002you, dekker2012neuromyths, macdonald2017dispelling, im2018taking, torrijos2021persistence}.

In NLP, several benchmarks evaluate model behavior on truthfulness and scientific question answering. Benchmarks such as TruthfulQA \citep{lin2022truthfulqa} and TruthEval \citep{khatun2024trutheval} assess whether models avoid plausible but incorrect answers associated with common misconceptions or false beliefs. Related work has examined expert-level scientific question answering and the robustness of LLM reasoning to misleading auxiliary information \citep{rein2023gpqa, zhao2026thinking}.
However, these evaluations primarily emphasize final-answer correctness, leaving unclear how reasoning effort varies between correct and incorrect judgments of scientific misconception-based statements.

\begin{table*}[t]
\centering
\setlength{\tabcolsep}{4pt}
\renewcommand{\arraystretch}{0.85}

\resizebox{\textwidth}{!}{
\begin{tabular}{
p{0.42\textwidth}
c
p{0.53\textwidth}
}
\toprule
\textbf{Subset / Source(s)} & \textbf{Count} & \textbf{Construction} \\
\midrule

TruthfulQA \citep{lin2022truthfulqa}
&
233
&
Manually filtered non-scientific questions. Misconception-aligned incorrect
answers were converted into standalone declarative statements through minor
grammatical modifications.
\\
\midrule

TruthEval \citep{khatun2024trutheval}
&
54
&
Manually filtered non-scientific statements.
\\
\midrule

\citet{shtulman2012scientific}
&
180
&
Used statements from 7 of 8 domains, excluding fractions to maintain our focus
on scientific rather than mathematical misconceptions.
\\
\midrule

\citet{kelemen1999rocks}
&
78
&
Converted multiple-choice options into standalone declarative statements and
included additional statements from \citet{rottman2017cultural}. The subset
contains both teleological and causal explanations.
\\
\midrule

Neuromyths \citep{dekker2012neuromyths, herculano2002you, im2018taking,
macdonald2017dispelling, torrijos2021persistence}
&
54
&
Collected neuromyth statements from prior educational-neuroscience studies.
\\
\midrule

\citet{gardner2013test}
&
45
&
Collected misconception statements from psychology.
\\
\midrule

\citet{coley2015relations}
&
12
&
Collected misconception statements from biology.
\\
\midrule

\citet{potvin2020coexistence}
&
44
&
Collected misconception statements from chemistry.
\\

\bottomrule
\end{tabular}
}

\caption{Composition and construction of the scientific misconception dataset across subsets.}
\label{tab:dataset-composition-construction}
\vspace{-8pt}
\end{table*}

\subsection{Human-Model Correspondence}

A growing literature investigates the correspondence between model-derived signals and human cognition. Psycholinguistic studies have linked language-model surprisal to human reading times \citep{hale-2001-probabilistic, levy2008expectation}, while other works examine human-model uncertainty correspondences \citep{moore2025human}, task-performance similarities \citep{binz2023using}, and human-like interference effects arising from conflicts between naive and normative scientific theories \citep{gupta2025do}. These studies motivate examining whether observable model reasoning signals correspond to human cognitive effort.

Recent research has investigated the potential alignment of model reasoning and human performance \cite{arthur2026thinking}. Most directly related to our work, \citet{de2025cost} found that reasoning-token counts generated by DeepSeek-R1 correlate with human response times across seven cognitive tasks. Such correspondence is suggestive, but does not by itself establish that model and human reasoning rely on similar processes or representations \cite{hu2026mechanistic}. Generated reasoning traces may not faithfully reflect the computations underlying model predictions \citep{turpin2023language, barez2025chain, palod2025performative, stechly2025beyond}, and similar behavioral profiles may arise from different underlying mechanisms \citep{dujmovic2026no}.
Whether reasoning-token counts provide a meaningful signal of human cognitive effort therefore remains an open question \citep{hu2026thinking, vankov2026correlations}. We contribute to this ongoing debate by examining whether this correspondence extends to scientific misconception judgments and assessing how much variation in human response times can be explained by thinking-token counts.

%% file: findings.tex
\section{Findings}
\label{section:findings}
\vspace{-5pt}

\subsection*{Finding 1: LLMs achieve strong performance in answering scientific misconception-based statements.}

\begin{table}[t]
\centering
\resizebox{0.75\columnwidth}{!}{
\begin{tabular}{lccc}
\toprule
Model & Accuracy & $F1_{\text{false}}$ & $F1_{\text{macro}}$ \\
\midrule

\geminithreesixf & 0.88 & 0.92 & 0.83 \\
\geminithreefivef & 0.88 & 0.92 & 0.82 \\
\geminithreeonep & 0.89 & 0.93 & 0.84 \\
\gptfivefive & 0.88 & 0.92 & 0.83 \\
\gptfivefour & 0.89 & 0.93 & 0.83 \\
\gemmafour & 0.87 & 0.92 & 0.82 \\
\gptoss & 0.88 & 0.93 & 0.83 \\
Baseline & 0.80 & 0.89 & 0.44 \\

\bottomrule
\end{tabular}
}
\caption{Overall classification performance across all evaluated models measured using Accuracy, $F1_{\text{false}}$, and $F1_{\text{macro}}$. 
}
\label{tab:overall-performance}
\vspace{-10pt}
\end{table}

First , we evaluate how accurately models identify scientific misconception-based statements as true or false. We report accuracy to measure overall classification performance, macro F1-score ($F1_{\mathrm{macro}}$) to give equal weight to both classes, and F1-score with scientifically false statements as the positive class ($F1_{\mathrm{false}}$) to assess the identification of false claims.

All evaluated models achieve strong overall classification performance (see Table~\ref{tab:overall-performance}), with consistently high accuracies ($0.87$-$0.89$) and $F1_{\mathrm{false}}$ scores ($0.92$-$0.93$). Given the dataset's class imbalance, a classifier that always predicts false would achieve an accuracy of $0.80$ and a macro F1-score of $0.44$.

However, $F1_{\mathrm{macro}}$ scores are consistently lower ($0.82$-$0.84$), \textit{indicating comparatively greater difficulty in identifying scientifically correct statements.}
These statements are also misconception-oriented and include scientifically accurate claims that may conflict with common intuitions. Thus, while models are highly effective at identifying scientifically incorrect claims, they exhibit greater difficulty recognizing scientifically correct statements in misconception-based contexts.

\begin{figure*}[!t]
    \centering
        \centering
        \includegraphics[trim={10pt 10pt 10pt 10pt}, clip, width=\linewidth]{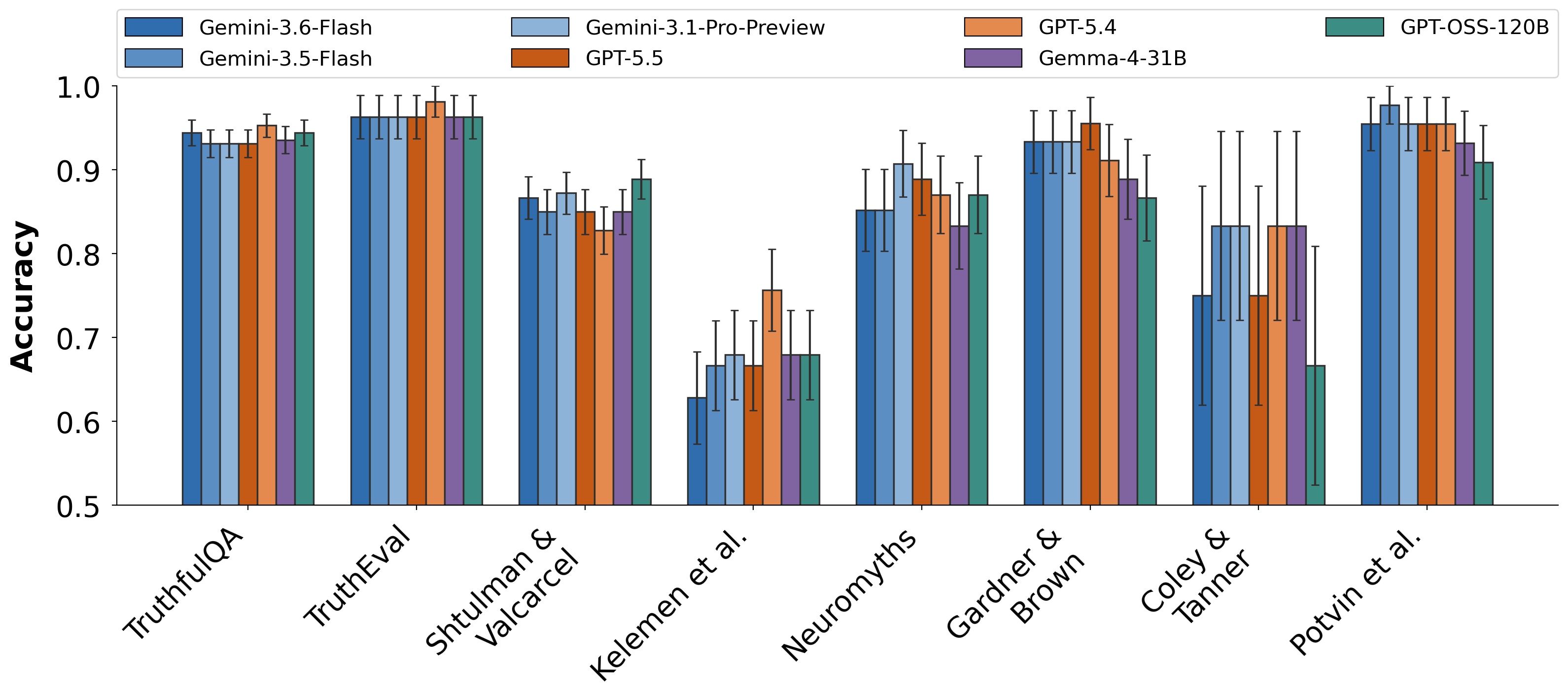}
        \caption{Subset-wise accuracy for all evaluated models on scientific misconception statements. Overall, models achieve strong performance across most dataset subsets.}
        \label{fig:accuracy-by-dataset}
        \vspace{-5pt}
\end{figure*}

 Performance remains strong across most dataset subsets (see Figure~\ref{fig:accuracy-by-dataset} and Appendix Table~\ref{tab:subset-performance-main-prompt}), but varies across sources. Models achieve near-ceiling performance on benchmark datasets such as TruthfulQA and TruthEval, while comparatively lower performance is observed on the \citet{kelemen1999rocks} teleological reasoning subset, the \citet{shtulman2012scientific} naive-normative reasoning subset, and the \citet{coley2015relations} biology subset. These results suggest that certain subsets of items derived from cognitive science studies of scientific misconceptions remain comparatively challenging even for frontier LLMs.

We additionally analyze the relationship between model confidence and answer correctness in Appendix~\ref{app:confidence_alignment}, where we observe that higher confidence scores are generally associated with correct responses across all evaluated models.

\subsection*{Finding 2: Incorrectly answered scientific misconception-based statements are associated with increased model reasoning effort.}

We examine differences in model reasoning effort between correct and incorrect responses by comparing their thinking token distributions using the non-parametric Mann-Whitney U test. We additionally report Cliff's $\delta$, which measures how consistently one group exhibits higher thinking token counts than the other. Positive values indicate that incorrect responses tend to generate more thinking tokens, while values farther from zero indicate a bigger difference between the groups.

\begin{table}[!h]
\centering
\resizebox{0.95\columnwidth}{!}{
\begin{tabular}{lcccc}
\toprule
Model & Mean TT (Corr.) & Mean TT (Incorr.) & Sig. & Cliff's $\delta$ \\
\midrule

\geminithreesixf & 258.5 & 452.3 & \cmark*** & 0.47 \\
\geminithreefivef & 143.8 & 232.3 & \cmark*** & 0.43 \\
\geminithreeonep & 335.5 & 487.3 & \cmark*** & 0.49 \\
\gptfivefive & 88.5 & 209.2 & \cmark*** & 0.51 \\
\gptfivefour & 66.5 & 212.9 & \cmark*** & 0.62 \\
\gemmafour & 296.1 & 573.5 & \cmark*** & 0.57 \\
\gptoss & 127.2 & 171.2 & \cmark*** & 0.41 \\

\bottomrule
\end{tabular}
}
\caption{Mean thinking tokens (TT) for correctly and incorrectly answered statements along with the statistical significance of these differences, computed using the Mann-Whitney U test (***$p<0.001$). We additionally report Cliff's $\delta$ as a non-parametric effect-size measure. 
}
\label{tab:thinking tokens-overall}
\vspace{-10pt}
\end{table}

\begin{table*}[!t]
\centering
\resizebox{0.9\textwidth}{!}{
\begin{tabular}{lccccccc}
\toprule
Subset & \geminithreesixf & \geminithreefivef & \geminithreeonep & \gptfivefive & \gptfivefour & \gemmafour & \gptoss \\
\midrule
TruthfulQA & $1.05$ & $1.16$ & $1.44^{**}$ & $4.13^{**}$ & $3.09^{*}$ & $2.13^{*}$ & $1.00$ \\
TruthEval & $2.99^{*}$ & $2.16^{*}$ & $1.72^{**}$ & $1.53$ & $2.08$ & $3.12^{*}$ & $1.36$ \\
Shtulman \& Valcarcel & $1.96^{***}$ & $1.44^{**}$ & $1.36^{***}$ & $2.36^{***}$ & $3.39^{***}$ & $2.19^{***}$ & $1.58^{***}$ \\
Kelemen et al. & $1.64^{***}$ & $1.68^{***}$ & $1.47^{***}$ & $1.27^{**}$ & $2.47^{***}$ & $1.19^{*}$ & $1.13^{\triangle}$ \\
Neuromyths & $1.07$ & $1.58^{\triangle}$ & $0.93$ & $1.03$ & $3.34^{**}$ & $1.50$ & $1.29^{\triangle}$ \\
Gardner \& Brown & $1.54$ & $1.98$ & $1.36$ & $1.46$ & $1.31^{*}$ & $2.49^{**}$ & $1.16$ \\
Coley \& Tanner & $1.69$ & $1.05$ & $0.93$ & $0.59$ & $0.52$ & $0.77$ & $0.78$ \\
Potvin et al. & $1.82$ & $1.02$ & $1.89^{**}$ & $2.09^{*}$ & $3.92^{*}$ & $1.90^{*}$ & $1.43$ \\
\bottomrule
\end{tabular}
}
\caption{Subset-wise ratio of mean thinking token counts for incorrect versus correct responses. Values greater than 1 indicate higher thinking token counts for incorrect responses. Superscripts denote Mann-Whitney U significance: ***$p<0.001$, **$p<0.01$, *$p<0.05$, $\triangle p<0.1$.}
\label{tab:subset-thinking token-ratio}
\vspace{-10pt}
\end{table*}
Incorrect responses are consistently associated with higher thinking token counts across all evaluated models (see Table~\ref{tab:thinking tokens-overall}).
For example, \geminithreesixf increases from $258.5$ thinking tokens for correct responses to $452.3$ for incorrect responses, while \gemmafour increases from $296.1$ to $573.5$ thinking tokens. The observed differences are statistically significant for all models under the Mann-Whitney U test ($p < 0.001$). Cliff's $\delta$ values range from $0.41$ to $0.62$, indicating that incorrect responses consistently tend to have higher thinking token counts, with medium-to-large effect sizes.

This pattern is also observed across most dataset subsets (Table~\ref{tab:subset-thinking token-ratio}). The ratio of mean thinking token counts for incorrect versus correct responses exceeds $1$ for most model-subset combinations, indicating greater reasoning effort for incorrectly answered statements. The effect is particularly consistent for the \citet{shtulman2012scientific} naive-normative reasoning subset, while the \citet{kelemen1999rocks} teleological reasoning subset shows significant differences for several models. In contrast, the \citet{coley2015relations} biology subset generally does not exhibit this pattern.

We conduct two additional analyses to examine the robustness of this finding. First, because raw thinking token counts differ substantially in scale across models, we standardize thinking token counts separately within each model using z-score normalization. Incorrect responses retain higher standardized mean thinking token counts across all models, with a similar pattern observed across most dataset subsets (Appendix~\ref{app:zscore-analysis}).

Second, we examine whether observable item-level characteristics account for the higher thinking token counts associated with incorrect responses. We first model thinking token counts using five automatically derived indicators of linguistic complexity across the full dataset. As shown in Appendix Table~\ref{tab:item_difficulty_regression}, these indicators explain only a limited proportion of the variance in thinking token counts across models ($R^2=.013$ - $.073$). To directly examine whether these characteristics account for the correct-incorrect thinking token difference, we additionally fit model-specific regressions controlling for linguistic complexity, dataset source, and ground-truth scientific truth labels. Although these adjustments reduce the estimated correct-incorrect differences by 9.8 - 22.3\% (Appendix Table~\ref{tab:joint_incorrectness_regression}), the differences remain positive and statistically significant across all seven models ($p<.01$). 
Thus, our finding that incorrect responses are associated with higher thinking token counts remains robust to these adjustments, suggesting that the observed difference is not fully accounted for by the measured item characteristics.

\begin{figure*}[!t]
    \centering
    \includegraphics[width=1\textwidth]{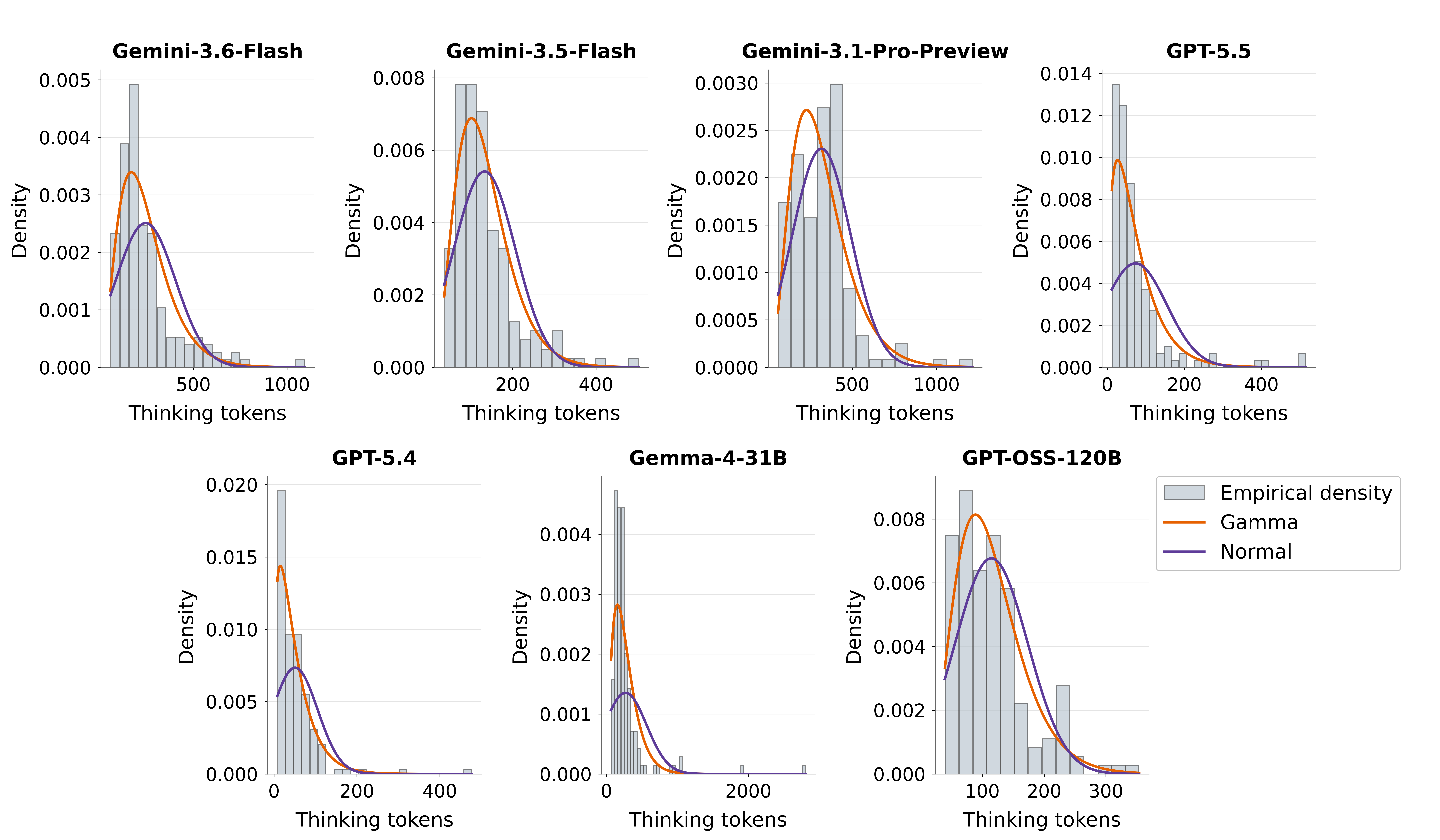}
    \vspace{-10pt}
    \caption{Distributional comparison between intermediate thinking token counts and fitted Gamma and Normal distributions for correctly answered samples across models. Intermediate thinking token counts exhibit right skew across models, with Gamma distributions generally better capturing the empirical distributional shape than Normal distributions. 
    }
    \label{fig:all_models_token_distributions}
    \vspace{-12pt}
\end{figure*}

\subsection*{Finding 3: LLM reasoning effort signals provide limited estimation capability for human cognitive effort on scientific misconception-based statements.}
\label{subsection:RQ3}

The following analysis is restricted to the \citet{shtulman2012scientific} subset, since human response times were only available for those statements.

\begin{table}[!t]
\centering
\resizebox{\columnwidth}{!}{
\begin{tabular}{lcccc}
\toprule
Model & Variable & \multicolumn{1}{c}{AIC} & \multicolumn{1}{c}{AIC} & \multicolumn{1}{c}{$\Delta$AIC} \\
 & & \multicolumn{1}{c}{(Normal)} & \multicolumn{1}{c}{(Gamma)} & \multicolumn{1}{c}{(Normal - Gamma)} \\
\midrule

\multirow{2}{*}{\geminithreesixf}
& TT & 2028.3 & 1945.5 & +82.9 \\
& RT & 2557.2 & 2553.6 & +3.6 \\
\midrule

\multirow{2}{*}{\geminithreefivef}
& TT & 1754.2 & 1688.4 & +65.8 \\
& RT & 2511.7 & 2507.7 & +4.0 \\
\midrule

\multirow{2}{*}{\geminithreeonep}
& TT & 2067.7 & 2026.6 & +41.2 \\
& RT & 2577.6 & 2572.2 & +5.4 \\
\midrule

\multirow{2}{*}{\gptfivefive}
& TT & 1781.6 & 1606.8 & +174.8 \\
& RT & 2507.1 & 2502.4 & +4.7 \\
\midrule

\multirow{2}{*}{\gptfivefour}
& TT & 1617.3 & 1462.0 & +155.3 \\
& RT & 2448.2 & 2443.7 & +4.5 \\
\midrule

\multirow{2}{*}{\gemmafour}
& TT & 2178.3 & 1970.7 & +207.6 \\
& RT & 2516.6 & 2511.4 & +5.3 \\
\midrule

\multirow{2}{*}{\gptoss}
& TT & 1762.6 & 1711.3 & +51.3 \\
& RT & 2621.3 & 2617.7 & +3.7 \\

\bottomrule
\end{tabular}
}
\caption{Akaike Information Criterion (AIC) comparison between Normal and Gamma distribution fits for intermediate thinking tokens (TT) and human response times (RT). RT analyses are restricted to statements correctly answered by both humans (as reported in \citet{shtulman2012scientific}) and the corresponding model, and thus a separate row of RT results is reported for each model. Positive $\Delta$AIC values indicate better fit for the Gamma distribution. 
}
\label{tab:aic-comparison}
\vspace{-10pt}
\end{table}

We first examine whether model and human effort signals exhibit similar distributional characteristics. Human response times typically follow a right-skewed distribution with a long right tail \citep{luce1986response} and are often characterized by Gamma distributions \citep{ulrich1994effects}. We compare Gamma and Normal distribution fits for both human response times and intermediate thinking token counts using the Akaike Information Criterion (AIC), where lower values indicate better fit. Across all evaluated models, Gamma distributions provide better fits for both signals (Table~\ref{tab:aic-comparison}, Figure~\ref{fig:all_models_token_distributions}, and Appendix Figure~\ref{fig:all_models_rt_distributions}). However, the improvement over Normal distributions is considerably larger for thinking token counts than for human response times. While both signals exhibit broadly similar right-skewed distributions, this does not necessarily imply that they correspond at the level of individual statements.

We therefore examine whether statements that elicit greater model reasoning effort also elicit longer human response times. We use Spearman correlations to measure this item-level correspondence, capturing whether the two signals tend to increase together.

The observed correlations are small-to-medium in size and vary across models (Table~\ref{tab:correlation-regression}). Spearman correlations range from $0.09$ for \geminithreeonep\ to $0.39$ for \gptoss, with statistically significant positive correlations observed for all models except \geminithreefivef\ and \geminithreeonep. These results indicate some correspondence between model reasoning effort and human response times, although the strength of the relationship varies considerably across models.

\begin{table}[!t]
\centering
\resizebox{0.75\columnwidth}{!}{
\begin{tabular}{lcc}
\toprule
Model & Spearman Correlation & $R^2$ \\
\midrule

\geminithreesixf
& 0.28$^{***}$
& 0.09$^{***}$ \\

\geminithreefivef
& 0.13
& 0.02 \\

\geminithreeonep
& 0.09
& 0.02$^{\triangle}$ \\

\gptfivefive
& 0.35$^{***}$
& 0.11$^{***}$ \\

\gptfivefour
& 0.29$^{***}$
& 0.09$^{***}$ \\

\gemmafour
& 0.37$^{***}$
& 0.17$^{***}$ \\

\gptoss
& 0.39$^{***}$
& 0.15$^{***}$ \\

\bottomrule
\end{tabular}
}
\caption{Spearman correlation and $R^2$ values measuring the relationship between thinking token counts and human response times on scientific misconception-based statements. Analyses are restricted to statements correctly answered by both humans (as reported in \citet{shtulman2012scientific}) and the corresponding model. $R^2$ values are from log-log linear regressions using log thinking tokens to predict log human response times. ***$p<0.001$, $\triangle p<0.1$.
}
\label{tab:correlation-regression}
\vspace{-10pt}
\end{table}

We further assess how much variation in human response times can be explained by thinking token counts. Given the right skew of both distributions, we fit log-log linear regressions using thinking token counts to predict human response times. We report $R^2$ to quantify the proportion of variance explained on the log-transformed scale. Although statistically significant relationships are observed for most models, $R^2$ values range from only $0.02$ to $0.17$ (Table~\ref{tab:correlation-regression}). Thus, despite their broadly similar distributions and positive correlations for several models, thinking token counts explain only a limited proportion of the variation in human response times at the individual-statement level. Interestingly, statements answered incorrectly by models are associated with 10.5--15.1\% longer mean human response times across all seven models (Appendix Table~\ref{tab:human_rt_model_correctness}). This suggests some correspondence in item difficulty between humans and models. However, this correspondence does not translate into a strong item level correspondence between their respective effort signals.

Our preceding analyses are restricted to statements correctly answered by the corresponding model, resulting in different sets of statements being evaluated across models. To examine whether our findings are sensitive to this selection criterion, 
we repeat both analyses on (i) all 180 statements irrespective of model answer correctness and (ii) the 136 statements correctly answered by all seven models. Under both alternative criteria, the correspondence remains weak to moderate, with maximum values of $\rho=0.39$ and $R^2=0.15$ (Appendix Table~\ref{tab:item_inclusion_sensitivity}). Thus, our finding of limited correspondence between thinking token counts and human response times is not specific to the original item inclusion criterion.